%% file: main.tex
\documentclass[10pt,twocolumn,letterpaper]{article}

\usepackage[pagenumbers]{cvpr}

\newcommand{\ours}{Ego4Wrist\xspace}

\definecolor{cvprblue}{rgb}{0.21,0.49,0.74}
\usepackage[pagebackref,breaklinks,colorlinks,allcolors=cvprblue]{hyperref}

\def\confName{CVPR}
\def\confYear{2027}

\title{\ours: What the Wrist Sees from Egocentric Videos}
\author{
Tomoya Kaichi\textsuperscript{1,2,3} \quad
Daichi Yashima\textsuperscript{1,3,4} \quad
Ryosuke Watanabe\textsuperscript{2} \quad
Koki Seno\textsuperscript{1} \\
Komei Sugiura\textsuperscript{1,3} \quad
Jeffrey Ichnowski\textsuperscript{4} \\[0.3em]
{\small \textsuperscript{1}Keio University \quad
\textsuperscript{2}KDDI Corporation \quad
\textsuperscript{3}Keio AI Research Center \quad
\textsuperscript{4}Carnegie Mellon University} \\[0.3em]
{\small \url{https://ego4wrist.github.io/}}
}

\begin{document}
\maketitle
\input{sec/0_abstract}
\input{sec/1_intro}
\input{sec/2_related_work}
\input{sec/3_method}
\input{sec/4_experiments}
\input{sec/5_llm_statement}
{
    \small
    \bibliographystyle{ieeenat_fullname}
    \bibliography{main}
}

\input{sec/X_suppl}

\end{document}

%% file: sec/0_abstract.tex
\begin{abstract}
Wrist-mounted observations provide detailed visual information about hand-object interactions and are widely used in robot manipulation policies.
However, despite the growing availability of human egocentric videos for manipulation learning, most are captured from head-mounted cameras, leaving wrist-view videos comparatively scarce.
To address this gap, we propose \ours, a framework that leverages head-mounted egocentric recordings for human wrist-view video synthesis, enabling existing datasets to serve as an additional source of wrist-view training data for robot learning.
\ours adapts a pretrained video diffusion model by jointly conditioning generation on the input egocentric video, reconstructed scene geometry rendered from the target wrist viewpoint, and hand-object interaction cues.
To handle the substantial viewpoint change, we introduce a geometry-aware 4D rotary position embedding that incorporates spatial correspondences between the egocentric and wrist views.
Experiments demonstrate that \ours generates high-fidelity wrist-view videos that preserve fine-grained hand-object interactions.
Furthermore, we find that augmenting robot policy training with the generated videos improves action prediction accuracy and downstream task success, highlighting the potential of leveraging large-scale egocentric video datasets for wrist-view supervision.
\end{abstract}

%% file: sec/1_intro.tex
\section{Introduction}
\label{sec:intro}

Human egocentric video has emerged as a scalable source of data for robot manipulation~\cite{EgoVLA,EgoScale,HANCE}.
These approaches leverage head-mounted human videos to derive action-relevant supervision for robot policy pretraining and subsequent adaptation to downstream manipulation tasks.
In contrast, robot demonstration datasets often include wrist-view observations~\cite{DROID}.
Wrist-view observations capture fine-grained visual details of gripper-object interactions and have been shown to facilitate manipulation policy learning~\cite{PlanSeqLearn,DiffusionPolicy,pi05}.
However, collecting robot demonstrations remains costly, limiting the volume and diversity of available training data and constraining the further scaling of vision-language-action models (VLAs)~\cite{EgoVLA,LAPA}.
Moreover, the predominantly head-mounted viewpoints of large-scale human egocentric datasets differ substantially from the wrist-view observations commonly used in robot manipulation policies, limiting their ability to directly provide wrist-view supervision.

\begin{figure}[t]
  \centering
   \includegraphics[width=1.0\linewidth]{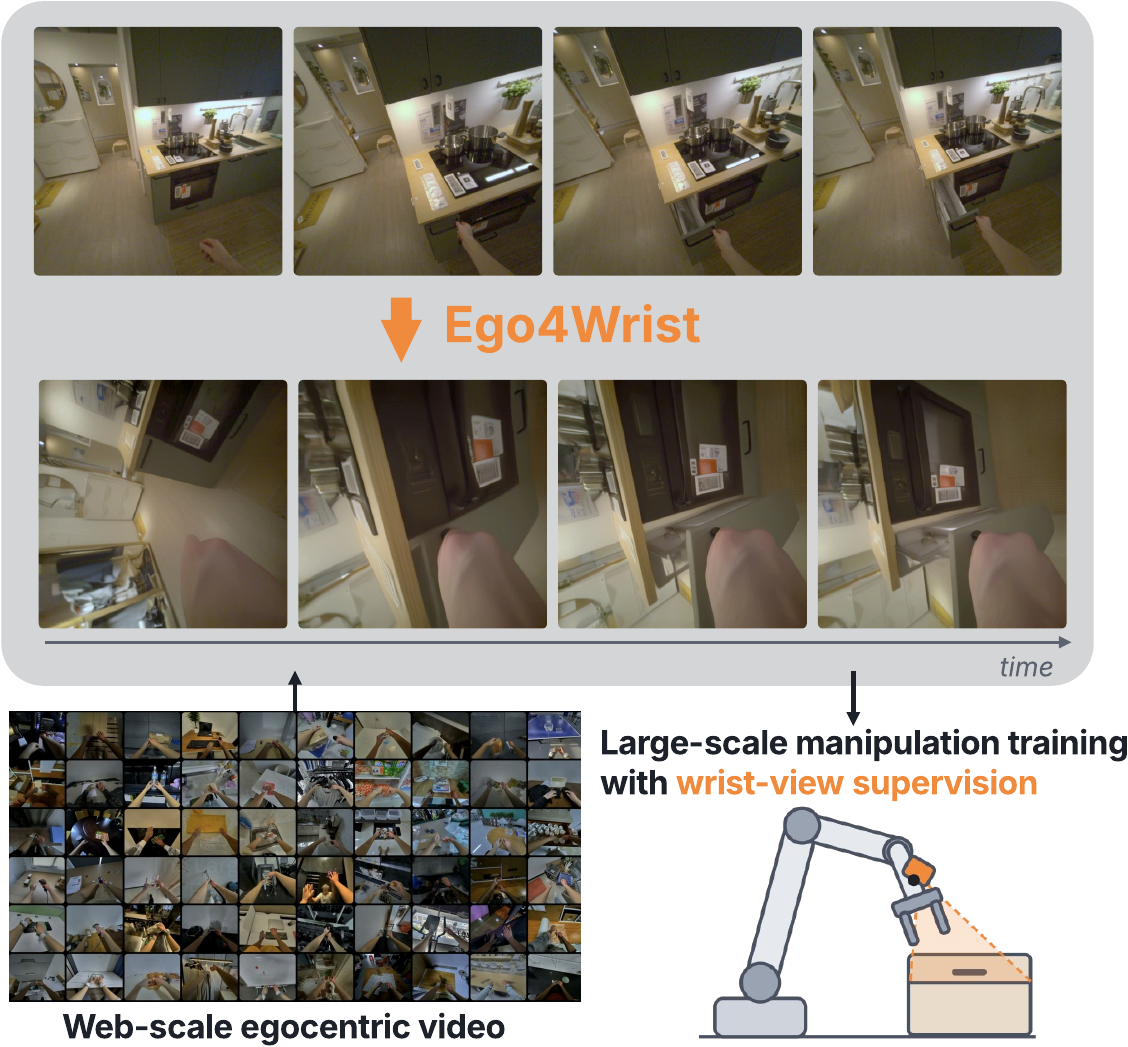}

   \caption{Given a head-mounted egocentric video, \ours synthesizes a wrist-view video while preserving hand-object interactions across a substantial viewpoint change. \ours enables large-scale human egocentric video collections to serve as a source of wrist-view training data for robot manipulation policy learning.}
   \label{fig:onecol}
\end{figure}

These limitations motivate leveraging large-scale human egocentric videos to obtain wrist-view supervision for robot policy learning (Fig.~\ref{fig:onecol}).
We find that incorporating human wrist-view videos into policy pretraining improves downstream robot manipulation performance, despite the appearance and embodiment differences between human hands and robot end effectors.
This finding suggests that human wrist-view observations provide transferable visual supervision for robot policy learning, and motivates the synthesis of wrist-view videos from existing head-mounted recordings to provide additional visual observations for policy pretraining.
We therefore focus on generating wrist-view videos that faithfully reproduce scene structure and hand-object interactions from the target viewpoint while remaining consistent with the source egocentric observations.

In this paper, we introduce \ours, a framework that leverages head-mounted egocentric recordings for human wrist-view video synthesis.
Synthesizing wrist-view videos from head-mounted recordings is challenging because substantial viewpoint change requires reconstructing scene content that may be partially or entirely occluded in the source view.
Moreover, preserving fine-grained hand-object interactions is particularly important for manipulation learning, yet these interactions can be difficult to reconstruct accurately from the source viewpoint.

\ours adapts a pretrained video diffusion model conditioned on the source egocentric video and reconstructed scene geometry rendered from the target wrist viewpoint.
To explicitly encode spatial correspondences between the source and target viewpoints, we introduce a geometry-aware 4D rotary positional embedding.
We further incorporate hand-centered visual features from the source video to better preserve fine-grained hand-object interactions in the generated wrist-view videos.

We first evaluate \ours on two datasets with ground-truth wrist-view recordings, assessing both overall generation quality and fidelity of hand-object interactions.
Results show that \ours consistently outperforms existing video generation and novel-view synthesis models, with improved fidelity in hand-object interaction regions.
We further evaluate the generated videos for robot manipulation policy pretraining.
Compared with conventional egocentric video pretraining using head-view observations alone, augmenting these videos with synthesized wrist views improves action prediction accuracy and increases success rates on downstream manipulation tasks in simulation.
These results demonstrate that generated human wrist-view videos can serve as an effective source of training data for robot manipulation learning.

Our contributions are as follows:
\begin{itemize}
    \item We introduce human ego-to-wrist video generation, a novel and practical task that converts head-mounted human recordings into human wrist-view videos for robot policy pretraining.
    \item We propose \ours, a geometry-aware video generation framework that combines cross-view spatial correspondences with hand-centered visual conditioning to preserve fine-grained hand-object interactions.
    \item We demonstrate improved wrist-view generation quality over existing baselines and show that pretraining with synthesized wrist-view videos improves downstream manipulation performance on a simulation benchmark.
\end{itemize}

%% file: sec/2_related_work.tex
\section{Related Work}
\label{sec:related_work}

\subsection{Cross-View Video Generation.}
Cross-view video generation aims to synthesize a scene from a different viewpoint while preserving its appearance and dynamics.
For dynamic scenes, ReCamMaster~\cite{ReCamMaster} conditions generation on a source video and target camera trajectory.
TrajectoryCrafter~\cite{TrajectoryCrafter}, EgoX~\cite{EgoX}, and WristWorld~\cite{WristWorld} combine source-view information with point-cloud renderings from target viewpoints to condition video diffusion models.
They apply this approach to camera trajectory redirection, exocentric-to-egocentric generation, and external-to-robot-wrist view generation, respectively.
Camera-aware positional encodings have also been explored for joint spatial and temporal control~\cite{BulletTime}.
A concurrent work, Ego2Wrist~\cite{e2w}, tackles the same task of synthesizing wrist-view videos from head-mounted egocentric recordings. Ego2Wrist generates wrist views directly using a video generation model and improves perceptual similarity, as measured by LPIPS~\cite{LPIPS}, through self-training guided by cross-view consistency.
In contrast, we focus on preserving scene geometry and hand--object interactions for robot policy pretraining, achieving higher pixel-wise and motion fidelity in the generated wrist views.

\subsection{Hand-Object Interaction-Aware Generation.}
Hand-object interaction-aware generation aims to synthesize images and videos with plausible hand articulation and hand-object interactions.
HANDI~\cite{HANDI} improves hand fidelity in video generation through a training loss based on estimated hand keypoints.
Unlike HANDI, our setting provides no initial target-view image.
Although PAM~\cite{PAM} generates videos without a ground-truth initial frame, it requires explicit hand-object geometry.
As discussed in Sec.~\ref{sec:hand_conditioning_motivation}, reliable skeleton supervision is difficult to obtain for wrist views, whose perspectives can differ substantially from those in the training data of off-the-shelf pose estimators.
Furthermore, 3D hand poses estimated from the head view can exhibit low reprojection errors in that view yet substantial misalignment in the wrist view.
We therefore use visual features from hand-centered crops of the source egocentric video to preserve hand-object interactions without requiring accurate wrist-view skeleton annotations.

\begin{figure*}[t]
  \centering
   \includegraphics[width=1.0\textwidth]{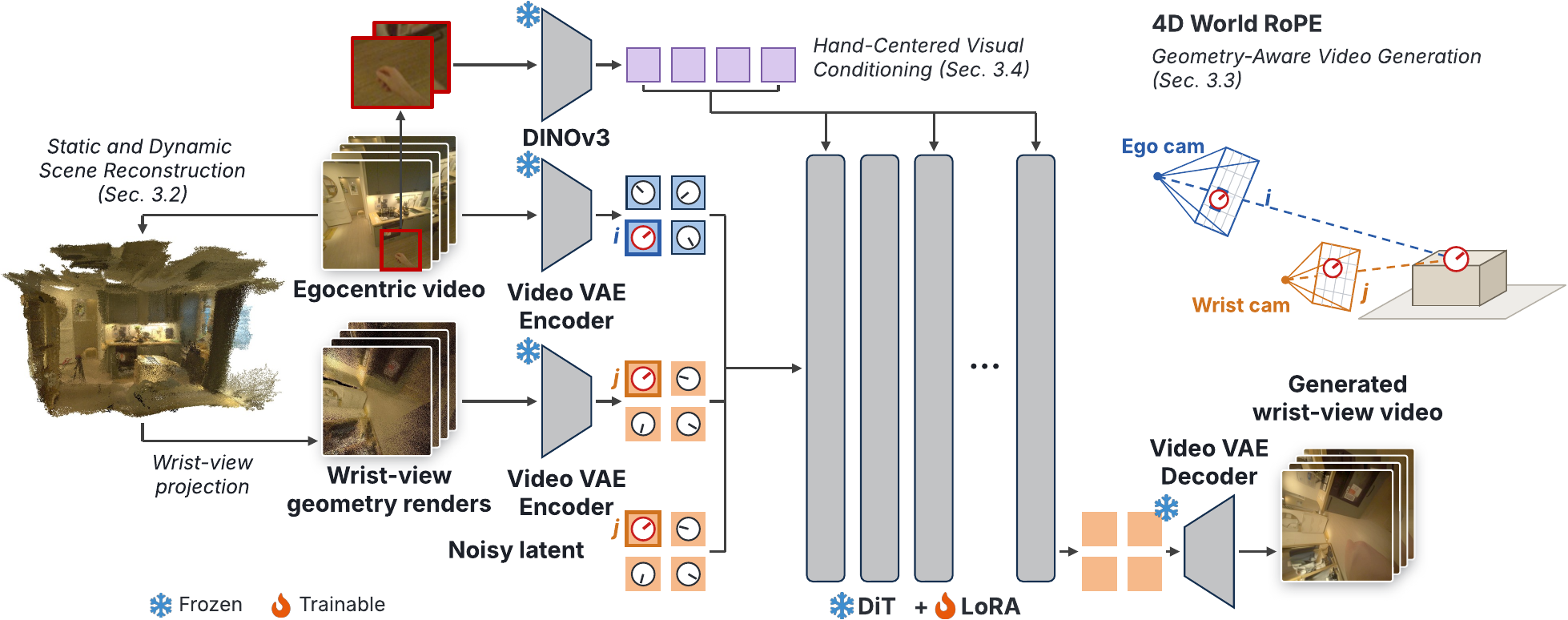}

   \caption{\textbf{Overview of \ours.}
We reconstruct a time-varying 3D scene from the head-view video and render it from the target wrist viewpoint.
The rendered video and the source video jointly condition a pretrained video DiT to synthesize the wrist-view video.
}
   \label{fig:overview}
\end{figure*}

\subsection{Human Video for Robot Learning.}
Human egocentric videos provide a scalable source of manipulation experience for robot learning.
EgoVLA~\cite{EgoVLA}, EgoScale~\cite{EgoScale}, and HANCE~\cite{HANCE} derive action-relevant supervision from human hand motion for pretraining and transfer to robot manipulation, while LAPA~\cite{LAPA} learns latent actions from visual transitions.
RwoR~\cite{RwoR}, Human2Dex~\cite{Human2Dex}, and WARPED~\cite{WARPED} construct robot-compatible wrist-view training data from human demonstrations through appearance adaptation, motion retargeting, or view synthesis.
Although EgoSuite~\cite{EgoSuite} includes captured human wrist views, existing head-only video collections lack these observations.
Our work synthesizes the missing human wrist views and investigates their additional benefit over head-view-only policy pretraining.

%% file: sec/3_method.tex
\section{Method}
\label{sec:method}
\subsection{Overview}
\label{sec:overview}

We study human ego-to-wrist video generation: synthesizing the observations of a wrist-mounted camera from a head-mounted egocentric video. As shown in Fig.~\ref{fig:overview}, \emph{Static and Dynamic Scene Reconstruction} (Sec.~\ref{sec:scene_reconstruction}) combines a static 3D reconstruction of the full recording with frame-specific geometry estimated from individual source frames.
\emph{Geometry-Aware Video Generation} (Sec.~\ref{sec:video_generation}) renders
this combined geometry from the target wrist viewpoints and conditions a video diffusion model on the renderings and source video while encoding geometric relationships across views through shared world-space coordinates.
\emph{Hand-Centered Visual Conditioning} (Sec.~\ref{sec:hand_conditioning}) further guides the generation of hand-object interactions.

Given an egocentric video $\mathbf I^e$, the source and target camera intrinsics $K^e$ and $K^w$, and camera trajectories $\{T_i^e,T_i^w\}$ expressed in a shared metric world coordinate system, our goal is to synthesize a wrist-view video $\widehat{\mathbf I}^w$ without target-view RGB observations at inference time.
Here, $T_i^e,T_i^w\in SE(3)$ denote camera-to-world transformations for the source and target viewpoints at frame $i$, respectively.
When the source-camera trajectory is unavailable, it can be estimated using camera pose estimation methods such as ORB-SLAM3~\cite{ORBSLAM3} or COLMAP~\cite{COLMAP}.
The target trajectory can be derived from estimated 3D hand poses and a fixed pose offset between the wrist and camera.

\subsection{Static and Dynamic Scene Reconstruction}
\label{sec:scene_reconstruction}
The large viewpoint disparity between head and wrist views leads to substantial missing regions when reprojecting a point cloud reconstructed from a single head-view frame into the wrist view.
Meanwhile, much of the wrist-view content moves during manipulation, motivating frame-by-frame 4D modeling of scene dynamics.
We therefore combine static and dynamic reconstruction. The static reconstruction integrates observations from multiple viewpoints across the entire egocentric video take to reduce missing geometry.
We then align frame-specific dynamic reconstructions with this more accurate static reference to obtain a consistent time-dependent scene representation.

\paragraph{Static scene reconstruction.}
Let $\mathcal{S}$ denote the resulting colored point cloud expressed in the shared metric world frame.
For computational efficiency, we build $\mathcal{S}$ from the frames $k \in \mathcal{K}$ sampled uniformly at 0.5\,fps over the entire take,
where $k^{+}$ denotes the sampled frame following $k$, in three steps.
First, we obtain a depth map $d_k$ for each frame based on MegaSaM~\cite{MegaSaM};
since the provided intrinsics $K^e$ and poses $T^e_k$ are available, we skip its camera tracking
and run only its consistent video depth optimization with the poses fixed.
Second, we remove pixels that are not static.
We back-project each pixel $\mathbf{u}$ with $d_k(\mathbf{u})$ and project it into frame $k^{+}$
to obtain the rigid flow $\mathbf{f}^{\mathrm{rig}}_k(\mathbf{u})$ that a static scene would induce,
and compare it with the RAFT~\cite{RAFT} flow $\mathbf{f}_k(\mathbf{u})$ computed inside MegaSaM
as the viewing angle
\begin{equation}
  r_k(\mathbf{u}) = \frac{1}{f}\bigl\|\mathbf{f}_k(\mathbf{u}) - \mathbf{f}^{\mathrm{rig}}_k(\mathbf{u})\bigr\|_2,
\end{equation}
where flows are in pixels of the original image and $f$ is the focal length.
Pixels whose discrepancy clearly exceeds that of static surfaces ($r_k(\mathbf{u}) > 5^\circ$)
and pixels labeled as hands by EgoHOS~\cite{EgoHOS} are discarded.
Third, we back-project the remaining pixels of all sampled frames into the world frame
and average the points and colors within each 1\,cm voxel to obtain $\mathcal{S}$.

\paragraph{Dynamic reconstruction and integration with static geometry.}
To capture scene dynamics, we apply \mbox{VGGT-$\Omega$}~\cite{VGGTOmega} to estimate per-frame depth and camera poses from the source egocentric video.
We align the estimated camera trajectory with the provided source trajectory to map the reconstruction into the shared metric world frame.
We then back-project the estimated depth and assign colors from the corresponding source images to obtain a frame-specific colored point cloud $\mathcal D_i$.
For each frame $i$, we combine this point cloud with the static reconstruction to obtain $\mathcal P_i=\mathcal S\cup\mathcal D_i$.
The resulting point-cloud sequence $\{\mathcal P_i\}$ supports wrist-view rendering and geometry-aware positional conditioning for video generation, as described in Sec.~\ref{sec:video_generation}.

\subsection{Geometry-Aware Video Generation}
\label{sec:video_generation}

We use the reconstructed geometry to condition a pretrained LTX-2 video diffusion Transformer~\cite{LTX25} in two complementary ways.
Target-view renderings provide visual guidance about the estimated scene layout, while geometry-aware 4D RoPE provides a shared positional reference for source and target tokens.

\paragraph{Wrist-view rendering and in-context conditioning.}
We render $\mathcal P_i$ using the target camera pose and intrinsics.
For a world-space point $\mathbf x$, let $\mathbf x_c$ denote its coordinates in the wrist-camera frame at frame $i$ and $\mathbf u_i^w$ its image coordinates in the wrist view.
We compute both as
\begin{equation}
    \begin{bmatrix}\mathbf x_c\\1\end{bmatrix}
    = (T_i^{w})^{-1}\begin{bmatrix}\mathbf x\\1\end{bmatrix},
    \qquad \mathbf u_i^w = \pi(K^{w}\mathbf x_c),
    \label{eq:wrist_projection}
\end{equation}
where $\pi$ denotes perspective division.
Rendering the point cloud from the target wrist viewpoint at each frame yields a sparse RGB video~$\mathbf C$.

We use a frozen video VAE to encode the wrist control video $\mathbf C$, the egocentric video $\mathbf I^e$, and, during training, the ground-truth wrist video $\mathbf I^w$.
We flatten their latent grids into token sequences $\mathbf G$, $\mathbf E$, and $\mathbf X_0$, respectively.
Following the general formulation of LTX-2 IC-LoRA~\cite{LTX2ICLoRA}, we use the egocentric and control tokens for in-context video conditioning.
Specifically, during training we obtain $\mathbf X_\sigma$ by adding noise to $\mathbf X_0$ at diffusion noise level $\sigma$ (Sec.~\ref{sec:training_inference}).
We concatenate the clean egocentric and control tokens with the noisy target tokens to form the input sequence
\begin{equation}
    \mathbf Z_\sigma = [\mathbf E;\mathbf G;\mathbf X_\sigma].
    \label{eq:input_sequence}
\end{equation}
Every video self-attention layer operates bidirectionally over the entire sequence.
At inference, we keep $\mathbf E$ and $\mathbf G$ fixed at every step and update only the target latents, which we initialize with Gaussian noise.

\begin{figure}[t]
  \centering
   \includegraphics[width=1.0\linewidth]{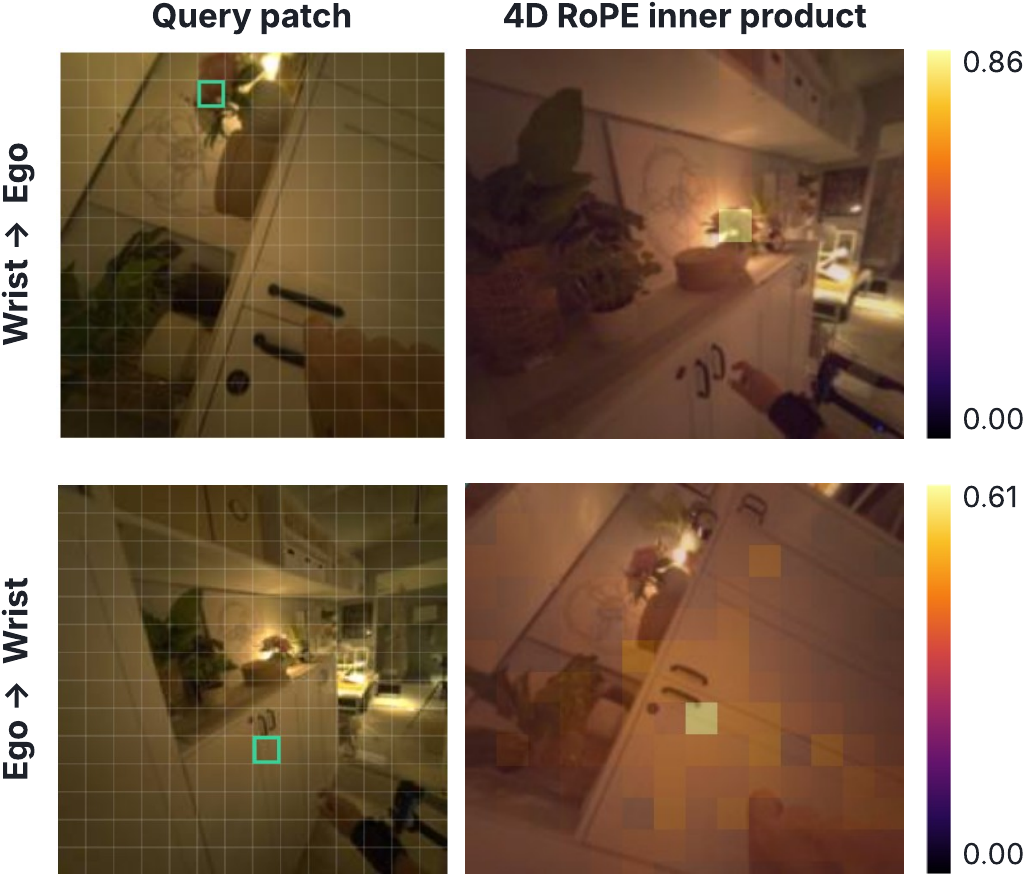}
   \caption{\textbf{4D World RoPE inner product} between a query patch (green box) and all patches in the other view. The peak lies on the patch observing the same 3D point, linking corresponding tokens across views.}

   \label{fig:RoPE}
\end{figure}

\paragraph{Four-dimensional rotary embeddings.}
Rotary position embeddings (RoPE)~\cite{su2024roformer} rotate queries and keys according to their token positions, allowing attention scores to encode relative positional information.
The wrist control and target share the same viewpoint, so corresponding patches have the same image coordinates.
LTX-2 therefore applies the same spatial rotation to queries and keys at corresponding locations.
Across the head and wrist views, however, patches at the same image coordinates can depict different parts of the scene.

To incorporate the 3D displacement and time difference between wrist-target and head-view patches into the attention computation, we introduce 4D RoPE.
We encode tokens from both views using a common time axis and a shared 3D world coordinate system.
For each token $i$, we define $\mathbf{p}_i=(t_i,\mathbf{x}_i)$ at the spatial center of its image patch and the temporal midpoint of its latent interval.
In the camera frame closest to $t_i$, let $\mathbf c_i$ be the camera center and $\mathbf d_i$ the unit direction of the ray through the patch center, both expressed in world coordinates.
We render the point cloud $\mathcal P_i$ in this view to estimate the distance $\lambda_i$ from the camera center along this ray.
The resulting space-time coordinate is
\begin{equation}
    \mathbf{p}_i = (t_i,\,\mathbf c_i+\lambda_i\mathbf d_i).
\end{equation}
Let $R(\mathbf{p}_i)$ denote the rotary transform with phases determined by the temporal and spatial coordinates of token $i$.
The attention logit between a wrist-target query $\mathbf{q}_i$ and an egocentric key $\mathbf{k}_j$ is proportional to
\begin{equation}
    \bigl(R(\mathbf{p}_i)\mathbf{q}_i\bigr)^\top
    \bigl(R(\mathbf{p}_j)\mathbf{k}_j\bigr)
    =
    \mathbf{q}_i^\top R(\mathbf{p}_j-\mathbf{p}_i)\mathbf{k}_j.
\end{equation}
The relative phase thus reflects the displacement between the patches in time and 3D space.
For a selected wrist-view patch, Fig.~\ref{fig:RoPE} shows the positional similarity induced by 4D RoPE for each patch in the head view at the same time step.

\subsection{Hand-Centered Visual Conditioning}
\label{sec:hand_conditioning}

Point-based rendering can undersample the nearby hand and manipulated objects.
We supplement it with local appearance features extracted from the source video~$\mathbf I^e$.

We use the wrist-camera trajectory to locate the camera wearer's hand in the egocentric video and crop the region around it, including any object being manipulated.
We estimate a fixed hand-root-to-wrist-camera transform $T_{w\leftarrow r}$ for each episode.
The synchronized camera poses then give the hand-root pose in the head-camera frame at frame $i$,
\begin{equation}
    T_{e\leftarrow r,i}=(T_i^e)^{-1}T_i^wT_{w\leftarrow r}.
    \label{eq:hand_transform}
\end{equation}
We center the crop on the projection of a fixed point in the hand-root frame and scale its image extent with depth to cover roughly the same physical region.
We use a frozen DINOv3 encoder~\cite{DINOv3} because its dense patch descriptors retain spatial detail within each crop, allowing target tokens to query individual regions of the hand and object.
For each target latent frame $k$, the pooled and projected descriptors from valid crops in the corresponding time interval form the reference features $\mathbf F_k$.

We inject the hand-centered features through cross-attention adapters placed after selected Transformer blocks.
For latent frame $k$, the adapter projects each wrist-target token's hidden state to a query and the DINOv3 reference features $\mathbf F_k$ to keys and values.
A learned null key with a zero value allows each token to downweight uninformative references.
For a target token with hidden state $\mathbf h$, let $\mathbf u$ denote its cross-attention output. The adapter updates the token as
\begin{equation}
    \mathbf h \leftarrow \mathbf h + b_k\,g(\mathbf h,\sigma)\,(\mathbf u W_O),
    \label{eq:hand_adapter}
\end{equation}
where $W_O$ is the adapter's output projection and $g(\mathbf h,\sigma)$ is a learned scalar gate that controls how much of the retrieved information is added to the token at diffusion noise level $\sigma$.
The indicator $b_k$ is one if frame $k$ has any valid reference tokens and zero otherwise.

\subsection{Training Objective}
\label{sec:training_objective}
We freeze the pretrained Transformer weights, video VAE, and DINOv3 encoder.
We jointly train LoRA~\cite{LoRA} updates to the query, key, value, and output projections of all video self-attention blocks, the geometric attention coefficients $\{\alpha_\ell\}$, and the hand-conditioning projector and adapters.
The image and geometry attention branches share the same LoRA-augmented projections.
The trainable components contain approximately 222 million parameters, about 1\% of the 22-billion-parameter backbone.

\subsection{Training and Inference}
\label{sec:training_inference}

During training, we apply flow matching~\cite{FlowMatching} to the target wrist-view latents.
Given the ground-truth latents $\mathbf X_0$, we sample Gaussian noise $\boldsymbol\epsilon\sim\mathcal N(\mathbf 0,\mathbf I)$ and a noise level $\sigma\sim\mathcal U[0,1)$.
The noisy target latents and the velocity along this linear path are
\begin{equation}
    \mathbf X_\sigma=(1-\sigma)\mathbf X_0+\sigma\boldsymbol\epsilon,
    \qquad
    \mathbf u=\boldsymbol\epsilon-\mathbf X_0.
    \label{eq:flow_path}
\end{equation}
Let $\mathbf v_\theta^w$ denote the predicted target velocity and $\mathcal Q$ the collection of conditioning inputs comprising the clean egocentric and wrist control latents $\mathbf E$ and $\mathbf G$, the token coordinates, and the hand-centered reference features.
We minimize the mean squared error over the target tokens,
\begin{equation}
    \mathcal L =
    \mathbb E_{(\mathbf X_0,\mathcal Q),\,\boldsymbol\epsilon,\,\sigma}
    \left[
        \frac{1}{N d_z}
        \left\|
            \mathbf v_\theta^w(\mathbf X_\sigma,\sigma;\mathcal Q)-\mathbf u
        \right\|_F^2
    \right],
    \label{eq:flow_loss}
\end{equation}
where $N$ is the number of target tokens and $d_z=128$ is their latent dimension.
Only the target stream receives noise and contributes to the loss, with equal weight across noise levels.

At inference, we initialize the target latents with Gaussian noise at $\sigma=1$ and integrate the predicted velocity to $\sigma=0$ using 30 Euler steps along the backbone's noise schedule.
At each step, we update only the target latents and keep the clean conditioning latents $\mathbf E$ and $\mathbf G$ fixed.
The frozen VAE decodes the final target latents into the generated wrist-view video $\widehat{\mathbf I}^{w}$.

%% file: sec/4_experiments.tex
\begin{table*}[t]
\centering
\caption{Full-frame wrist-view video quality on Hoi! and EgoPro.
WC denotes naive Wrist-view Conditioning through a jointly VAE-encoded video canvas.
GAC and HC denote Geometry-Aware Conditioning and Hand-Centered Visual Conditioning, respectively.
The best and second-best results in each column are highlighted in bold and underlined, respectively.}
\label{tab:video_quality}
\footnotesize
\setlength{\tabcolsep}{2pt}
\renewcommand{\arraystretch}{1.10}
\begin{tabular*}{\textwidth}{@{\extracolsep{\fill}}lcccccccc@{}}
\toprule
& \multicolumn{4}{c}{Hoi!} & \multicolumn{4}{c}{EgoPro} \\
\cmidrule(lr){2-5}\cmidrule(lr){6-9}
Method
& PSNR$\uparrow$ & SSIM$\uparrow$ & LPIPS$\downarrow$ & tOF$\downarrow$
& PSNR$\uparrow$ & SSIM$\uparrow$ & LPIPS$\downarrow$ & tOF$\downarrow$ \\
\midrule
Wan2.2~\cite{Wan22}
& $17.43$ & $0.614$ & $0.495$ & $2.940$
& $15.42$ & $0.595$ & $0.479$ & $6.014$ \\
LTX-2~\cite{LTX2}
& $18.53$ & $0.647$ & $0.467$ & $2.731$
& $16.18$ & $0.593$ & $\underline{0.460}$ & $4.965$ \\
EgoX~\cite{EgoX}
& $22.21$ & $0.720$ & $\mathbf{0.263}$ & $1.504$
& $15.65$ & $0.571$ & $0.516$ & $5.146$ \\
TrajectoryCrafter~\cite{TrajectoryCrafter}
& $21.48$ & $0.744$ & $0.319$ & $1.556$
& $15.12$ & $0.570$ & $0.557$ & $5.664$ \\
Ego2Wrist~\cite{e2w}
& $18.42$ & $0.626$ & $0.466$ & $2.452$
& $16.30$ & $0.590$ & $\mathbf{0.444}$ & $2.969$ \\
\cmidrule(lr){1-9}
LTX-2 + WC
& $\underline{23.34}$ & $\mathbf{0.775}$ & $0.308$ & $\underline{1.447}$
& $16.23$ & $0.610$ & $0.515$ & $2.991$ \\
LTX-2 + GAC
& $23.29$ & $\underline{0.774}$ & $0.306$ & $1.448$
& $\underline{16.48}$ & $\underline{0.619}$ & $0.505$ & $\mathbf{2.900}$ \\
\ours (LTX-2 + GAC + HC)
& $\mathbf{23.41}$ & $\underline{0.774}$ & $\underline{0.303}$ & $\mathbf{1.441}$
& $\mathbf{16.69}$ & $\mathbf{0.620}$ & $0.491$ & $\underline{2.907}$ \\
\bottomrule
\end{tabular*}
\end{table*}

\section{Experiments}
\label{sec:experiments}

We quantitatively evaluate \ours in terms of the fidelity of generated wrist-view videos and their effectiveness for robot manipulation policy learning.
First, we assess video quality on Hoi!~\cite{Hoi} and EgoSuite~\cite{EgoSuite}.
Second, we use the generated videos to pretrain SmolVLA~\cite{SmolVLA} and evaluate action prediction and downstream manipulation performance on LIBERO~\cite{LIBERO}.

\subsection{Wrist-View Video Generation Evaluation}
\label{sec:exp_video}

\paragraph{Experimental Settings.}
We evaluate on Hoi!~\cite{Hoi} and the EgoPro subset of EgoSuite~\cite{EgoSuite}, both of which provide ground-truth wrist-view videos paired with head-view recordings.
Dataset sizes and data splits are detailed in Sec.~\ref{sec:dataset_splits}.

We compare against two video generation foundation models, Wan2.2~\cite{Wan22} and LTX-2~\cite{LTX2}, and two state-of-the-art novel-view video synthesis models, EgoX~\cite{EgoX} and TrajectoryCrafter~\cite{TrajectoryCrafter}.
Wan2.2 and LTX-2 are trained to directly generate wrist-view videos from head-view videos.
EgoX and TrajectoryCrafter, like our method, are conditioned on videos obtained by projecting reconstructed 3D or 4D point clouds into the target view.
We also compare with Ego2Wrist~\cite{e2w}, a method that synthesizes wrist-view videos from a head-view video and a task description.
For Table~\ref{tab:video_quality}, we retrain Ego2Wrist using the same data splits as \ours and the other baselines.
For Table~\ref{tab:ego2wrist_unseen}, we reuse the \ours checkpoint from Table~\ref{tab:video_quality} and compare it with the publicly released Ego2Wrist model~\cite{Ego2WristModel}.
We restrict this comparison to EgoPro test takes that were not used to train the released model.
Finally, to compare the two methods without ground-truth wrist poses at inference, we evaluate \ours using wrist poses estimated from the input egocentric video (Table~\ref{tab:ego2wrist_estimated_poses}).

To assess the contributions of the proposed components, we consider two ablation variants of our model, which uses LTX-2 as its backbone.
\emph{LTX-2 + WC} naively incorporates the egocentric video and wrist control through canvas-based \emph{Wrist-view Conditioning} (WC).
\emph{LTX-2 + GAC} replaces this naive conditioning with the \emph{Geometry-Aware Conditioning} (GAC) described in Sec.~\ref{sec:video_generation}.
The full model, \emph{LTX-2 + GAC + HC}, further incorporates the \emph{Hand-Centered Visual Conditioning} (HC) described in Sec.~\ref{sec:hand_conditioning}.
Implementation details for our method, the baselines, and the ablation variants are provided in Sec.~\ref{sec:implementation}.

We measure full-frame reconstruction quality using PSNR~\cite{PSNR}, SSIM~\cite{SSIM}, and LPIPS~\cite{LPIPS}, and assess motion fidelity using tOF~\cite{TecoGAN}.
PSNR and SSIM measure pixel-level and structural agreement, respectively, whereas LPIPS measures differences between AlexNet~\cite{AlexNet} features of generated and ground-truth frames.
tOF measures the difference between optical flow fields estimated from consecutive frames of generated and ground-truth videos.
This temporal evaluation is particularly relevant to wrist-view synthesis, where faithfully reproducing wrist-camera motion and hand-object interactions is important.
Higher PSNR and SSIM and lower LPIPS and tOF indicate better quality.
\paragraph{Results.}
\label{sec:exp_overall}

Table~\ref{tab:video_quality} summarizes the quantitative results for the baselines, the two ablation variants, and our full model.
\ours reconstructs the target wrist views with greater pixel-level accuracy and structural agreement than the external baselines, as reflected by PSNR and SSIM.
The lower tOF values further indicate that the generated videos more faithfully reproduce motion in the target view, including motion induced by wrist-camera movement.
The ablations show that GAC is particularly beneficial on EgoPro, while adding HC to \emph{LTX-2 + GAC} improves PSNR and LPIPS on both datasets.

The contrasting results on Hoi! and EgoPro suggest that reconstruction quality affects the benefit of geometric conditioning.
\ours and its variants follow the same conditioning strategy as EgoX and TrajectoryCrafter, reconstructing 3D point clouds solely from the egocentric video and using their wrist-view projections as conditioning inputs, whereas Wan2.2, LTX-2, and Ego2Wrist generate wrist views directly from the input video.

On Hoi!, the wrist camera is mounted on the dorsal side, and the head and wrist cameras often capture the same scene content.
Consequently, wrist-visible surfaces are well represented in the reconstructed point cloud, favoring geometry-aware methods across all four metrics.
On EgoPro, the palm-side camera instead captures palm and object surfaces that are often occluded in the head view.
The resulting point clouds have poorly defined boundaries; conditioning on their wrist-view projections can therefore produce blurred images and increase LPIPS~\cite{LPIPS}.

\begin{table}[t]
\centering
\caption{Effect of HC on hand-boundary and background reconstruction on Hoi!.
GAC and GAC+HC denote \emph{LTX-2 + GAC} (\ours w/o HC) and \ours, respectively.
Band15 comprises pixels within 15 pixels on either side of the hand-mask boundary.
$\Delta$ denotes the change from GAC to GAC+HC.}
\label{tab:hand_boundary}
\footnotesize
\renewcommand{\arraystretch}{1.10}
\begin{tabular}{lccc}
\toprule
& \multicolumn{3}{c}{PSNR (dB)$\uparrow$} \\
\cmidrule(lr){2-4}
Region & GAC & GAC+HC & $\Delta$ \\
\midrule
Band15 & 22.09 & 22.79 & $\mathbf{+0.70}$ \\
Background & 24.18 & 24.22 & $+0.04$ \\
\bottomrule
\end{tabular}
\end{table}

Nevertheless, \ours outperforms all external baselines on EgoPro in PSNR, SSIM, and tOF, indicating better spatial and temporal agreement with the ground truth.
Adding the generated EgoPro wrist videos to policy pretraining improves manipulation success (Sec.~\ref{sec:exp_policy}), which suggests that the mild blur has limited impact on their usefulness as training data.

\begin{figure}[t]
  \centering
   \includegraphics[width=1.0\linewidth]{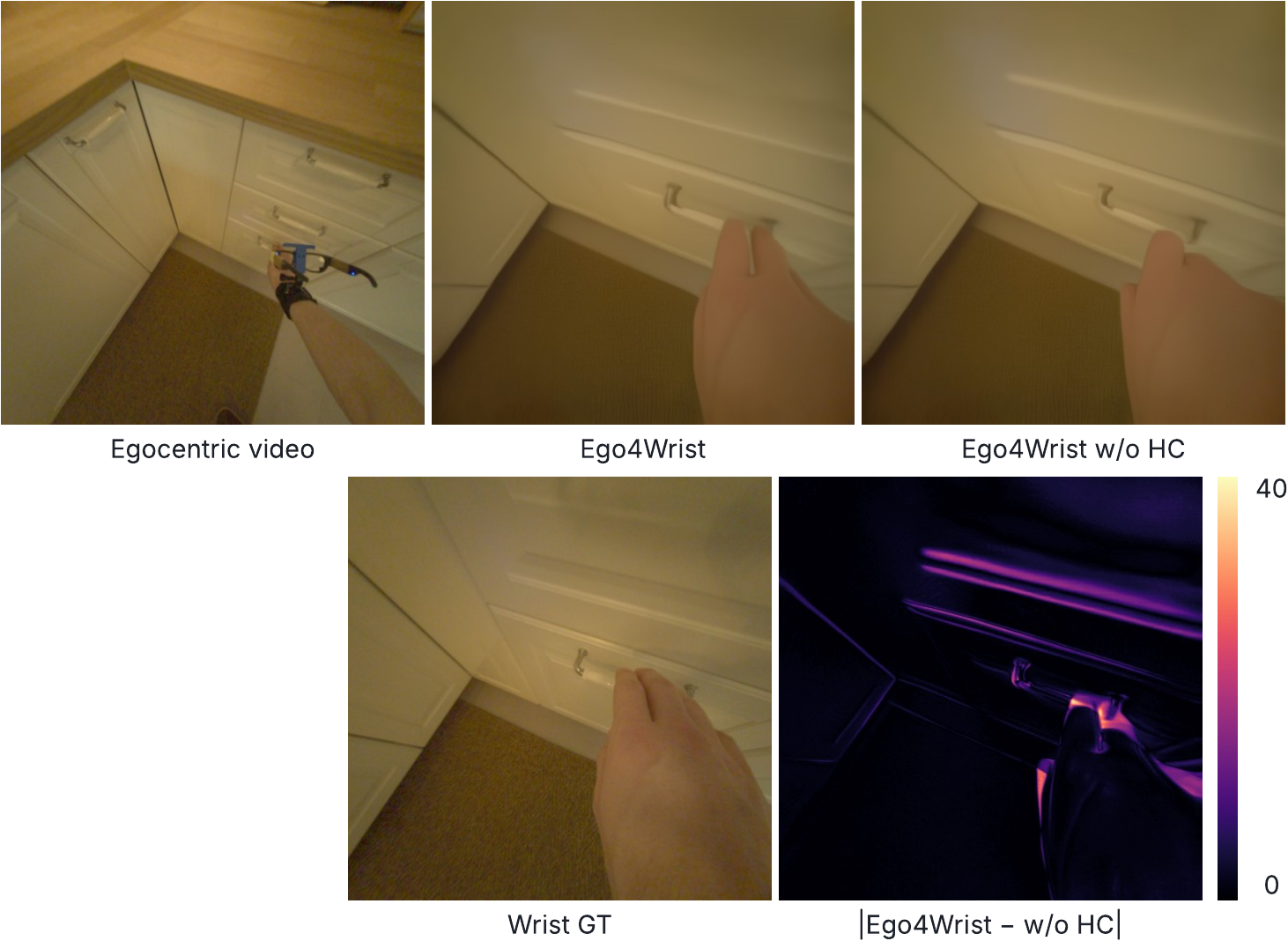}
\caption{\textbf{Effect of Hand-Centered Visual Conditioning (HC).} The difference between \ours with and without HC (right) concentrates on the hand contour and the manipulated drawer handle, showing that HC mainly refines the hand and its interaction with nearby objects.}
   \label{fig:hc}
\end{figure}

\paragraph{Effect of Hand-Centered Visual Conditioning.}
The gains from HC remain modest in the full-frame metrics, particularly on Hoi! (Table~\ref{tab:video_quality}).
To investigate this, we compute pixel-wise differences between videos generated by \emph{LTX-2 + GAC} (\ours w/o HC) and the full \ours model.
Table~\ref{tab:hand_boundary} reports video generation quality separately for Band15, a band extending 15 pixels inward and outward from the hand contour, and Background, the region outside the hand mask dilated by 15 pixels.
We define these regions using hand masks extracted from the ground-truth wrist-view frames with SAM~3~\cite{SAM3}.
Table~\ref{tab:hand_boundary} shows that HC improves PSNR by $0.70$\,dB in Band15, whereas the background PSNR changes by only $+0.04$\,dB.
This result and the pixel-wise difference map in Fig.~\ref{fig:hc} show that HC primarily improves reconstruction quality near the hand boundaries, while leaving the background largely unchanged.
In Hoi!, hand regions occupy only approximately 14\% of the frame area on average.
This spatially localized improvement helps explain why the gains are less apparent in the full-frame evaluation in Table~\ref{tab:video_quality}.

\begin{figure*}[t]
  \centering
   \includegraphics[width=1.0\textwidth]{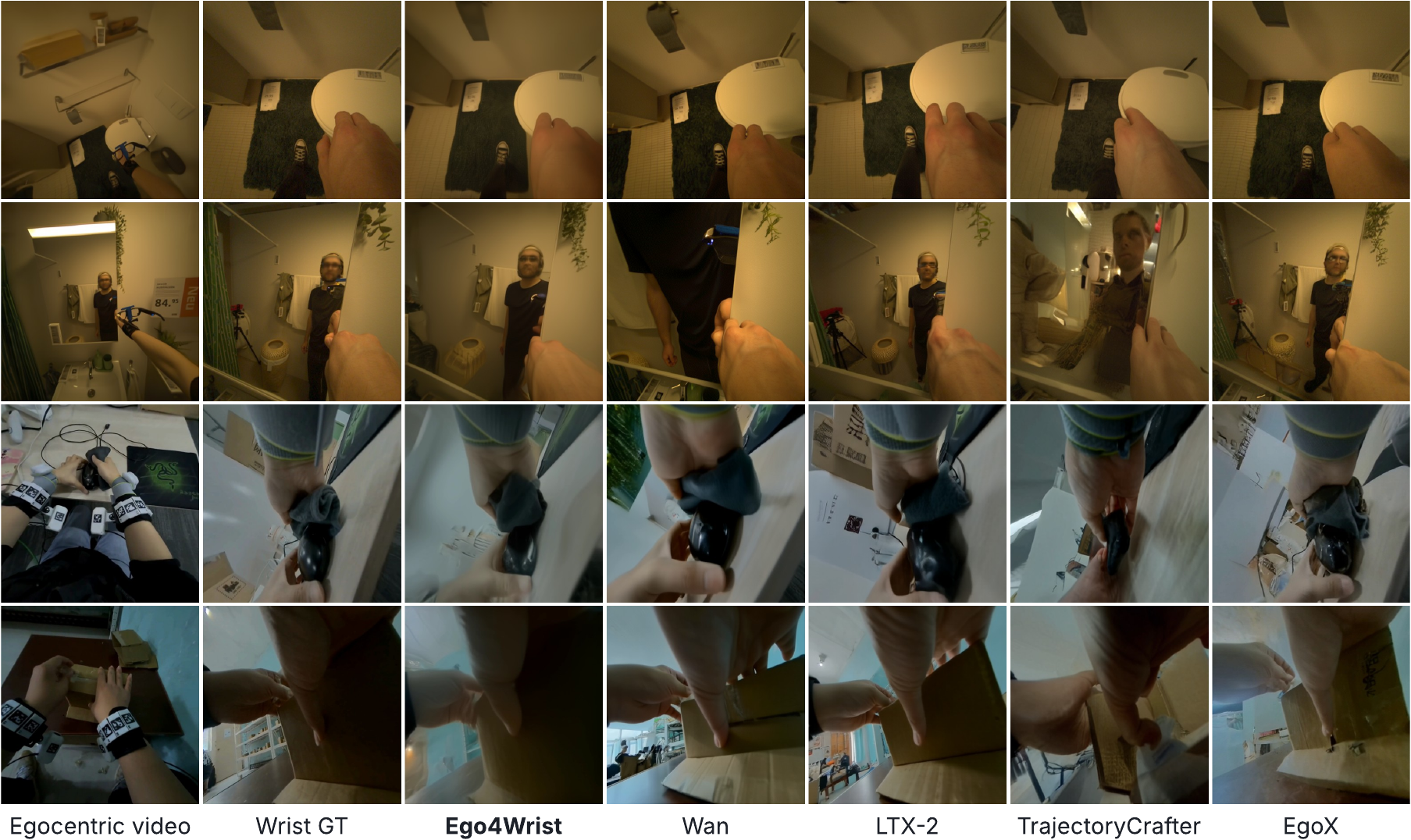}
   \caption{\textbf{Qualitative comparison.} Given an egocentric video (left), \ours generates wrist-view frames whose hand pose and scene geometry (background and objects) are consistent with the ground truth (Wrist GT).}
   \label{fig:qualitative}
\end{figure*}

Fig.~\ref{fig:qualitative} compares \ours with the baselines.
When the hand touches the toilet lid in the first row, \ours reproduces the lid position and the hand shape in close agreement with the ground truth.
In the second row, the wrist camera captures the person's reflection in a mirror.
Reflections can reduce the accuracy of point-cloud reconstruction, but \ours generates a wrist view in which the person's appearance and the surrounding bathroom layout are consistent with the egocentric input.
With the wrist camera mounted on the palm side, the hand largely occludes the mouse in the third row and the box in the fourth row.
The baselines generate incorrect object appearances, hand shapes, or background content.
For example, LTX-2 introduces scene content that is absent from the ground truth.
\ours produces the object, the grasping hand, and the background in closer agreement with the ground truth.
These results suggest that reconstructed scene geometry and hand-centered visual features help preserve scene structure and hand-object interactions, even in scenes with unusual visual content or substantial occlusion.

\paragraph{Comparison with Ego2Wrist.}
\label{sec:exp_ego2wrist}
Ego2Wrist~\cite{e2w} is concurrent work that shares our goal of synthesizing wrist-view videos from egocentric recordings, but differs in its formulation and evaluation emphasis.
It generates both wrist views from an egocentric video and a task description without wrist-pose input, and evaluates perceptual similarity using LPIPS as its primary metric, supplemented by human judgments.
On the other hand, \ours explicitly conditions generation on reconstructed scene geometry and a target wrist-camera trajectory.
Together with hand-centered visual features, this design aims to preserve scene layout and hand--object interactions, emphasizing pixel-level and motion fidelity for policy pretraining.

\begin{table}[t]
\centering
\caption{Comparison on the subset of EgoPro test takes from Table~\ref{tab:video_quality} unseen by the released Ego2Wrist model during training (574 windows from 12 takes). The \ours checkpoint is unchanged.}
\label{tab:ego2wrist_unseen}
\footnotesize
\setlength{\tabcolsep}{3pt}
\begin{tabular}{lcccc}
\toprule
Method & PSNR$\uparrow$ & SSIM$\uparrow$ & LPIPS$\downarrow$ & tOF$\downarrow$ \\
\midrule
Ego2Wrist~\cite{e2w} (released) & 16.40 & 0.583 & \textbf{0.465} & 2.713 \\
\ours (Ours) & \textbf{17.07} & \textbf{0.617} & 0.488 & \textbf{2.577} \\
\bottomrule
\end{tabular}
\end{table}

We conduct three comparisons that account for differences in training data and wrist-pose availability.
In Table~\ref{tab:video_quality}, we train and evaluate Ego2Wrist and \ours on the same splits (Sec.~\ref{sec:dataset_splits}).
In Table~\ref{tab:ego2wrist_unseen}, we use the released Ego2Wrist checkpoint~\cite{Ego2WristModel}, trained on approximately 940 hours of paired videos from four datasets, including EgoPro.
Some EgoPro test takes in Table~\ref{tab:video_quality} were used to train this checkpoint.
We exclude those takes and evaluate both methods on the remaining subset, reusing the same \ours checkpoint without further training.

Table~\ref{tab:ego2wrist_estimated_poses} evaluates \ours without ground-truth wrist poses at inference.
We estimate wrist-camera poses from the egocentric video using WiLoR~\cite{WiLoR} and the procedure in Sec.~\ref{sec:ours_implementation}.
We select this subset directly from the EgoPro test windows in Table~\ref{tab:video_quality}, retaining windows in which the right hand is detected in every frame.

\begin{table}[t]
\centering
\caption{Wrist-pose evaluation on EgoPro test windows from Table~\ref{tab:video_quality} with a right-hand detection in every frame (583 windows from 31 takes). We fine-tune \ours on estimated poses and use a learned correction at inference. AprilTag poses provide a reference.}
\label{tab:ego2wrist_estimated_poses}
\footnotesize
\setlength{\tabcolsep}{2.1pt}
\begin{tabular}{llcccc}
\toprule
Method & Wrist pose & PSNR$\uparrow$ & SSIM$\uparrow$ & LPIPS$\downarrow$ & tOF$\downarrow$ \\
\midrule
Ego2Wrist~\cite{e2w} (released) & -- & 15.96 & 0.572 & 0.451 & 2.378 \\
Ego2Wrist~\cite{e2w} (retrained) & -- & 16.15 & 0.576 & \textbf{0.441} & 2.377 \\
\midrule
\textcolor{gray}{\ours} & \textcolor{gray}{AprilTag} & \textcolor{gray}{16.49} & \textcolor{gray}{0.604} & \textcolor{gray}{0.492} & \textcolor{gray}{2.292} \\
\ours & Estimated & \textbf{16.37} & \textbf{0.602} & 0.492 & \textbf{2.278} \\
\bottomrule
\end{tabular}
\end{table}

Across these comparisons, Ego4Wrist consistently outperforms Ego2Wrist in PSNR, SSIM, and tOF. Ego2Wrist achieves lower LPIPS on EgoPro, whereas Ego4Wrist also achieves lower LPIPS on Hoi!.
These results are consistent with the methods' different emphases on spatial and temporal fidelity and perceptual similarity.
Even when ground-truth wrist poses are replaced with estimates (Table~\ref{tab:ego2wrist_estimated_poses}), \ours retains its advantage in all three metrics.
Pretraining with wrist videos generated by \ours, which preserve scene structure and motion, benefits policy learning, as shown in Sec.~\ref{sec:exp_policy} and Sec.~\ref{sec:supp_policy}.

\subsection{Robot Manipulation Policy Learning}
\label{sec:exp_policy}

We investigate whether generated wrist views provide useful additional observations for policy pretraining.
We select 60 hours of EgoSuite (EgoPro) recordings from takes not used to train \ours.
From the same takes, we construct three pretraining datasets that differ in their visual observations.
\emph{Head Only} contains only the original head-view videos.
\emph{Head + Synth. Wrist} augments these videos with the synchronized wrist views synthesized by \ours.
\emph{Head + Captured Wrist} instead uses the recorded wrist-view videos and serves as the upper-bound reference.
The three datasets share the underlying demonstrations and head-view observations.

\paragraph{Experimental Settings.}
We pretrain SmolVLA~\cite{SmolVLA} on each dataset.
We select SmolVLA because its original pretraining uses approximately 100 hours of robot data, a scale comparable to our 60 hours of human demonstrations.
Following its original training strategy, we keep the vision-language model frozen and train the action expert.
Prior work on learning from human videos uses camera-frame wrist poses as action supervision~\cite{EgoVLA} and fingertip distances as proxies for gripper opening~\cite{Phantom}.
In our pretraining setup, the action labels consist of the wrist position and orientation expressed in the head-camera coordinate frame, together with the distance between the thumb and middle fingertips as a scalar grasp-aperture signal.

\begin{figure}[t]
  \centering
   \includegraphics[width=1.0\linewidth]{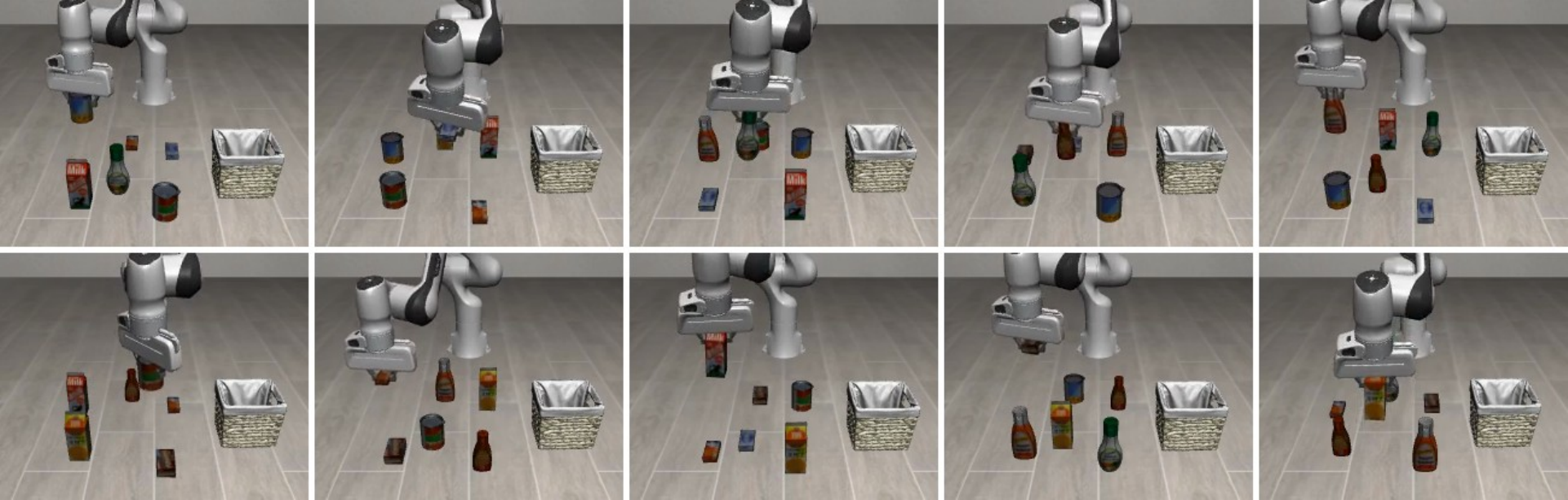}
   \caption{Qualitative results on the LIBERO-Object benchmark using a policy pretrained with wrist-view videos generated by \ours.}
   \label{fig:libero}
\end{figure}

We first evaluate action prediction over a 50-step horizon on EgoPro takes excluded from training both the policies and \ours.
At evaluation time, \emph{Head Only} receives only head-view observations, whereas both wrist-conditioned policies receive head-view and captured wrist-view observations, regardless of whether synthesized or captured wrist views were used during pretraining.
We report the Euclidean distance error of wrist positions and the mean angular error (MAE) of wrist orientations in radians; lower values indicate better predictions.
This evaluation measures how the different pretraining observations affect action prediction before assessing closed-loop task execution.

We then evaluate transfer to robot manipulation on all 10 tasks in the LIBERO-Object suite of LIBERO~\cite{LIBERO}.
As illustrated in Fig.~\ref{fig:libero}, each task requires the robot to pick up the specified grocery item from those scattered on the floor and place it in a basket.
We fine-tune each pretrained policy on 500 official demonstrations, with 50 demonstrations per task.

To align the robot setup with egocentric pretraining, we reposition the wrist camera beneath the end effector and represent both states and actions as absolute wrist-camera poses in the agent-view camera coordinate frame.
We evaluate each policy over 50 episodes per task using LIBERO's predefined initial states.
The camera placement and image orientation are consistent between fine-tuning and evaluation.
Success is determined by LIBERO's standard success criterion.

\paragraph{Results.}
Table~\ref{tab:policy_learning} shows that \emph{Head + Synth. Wrist} achieves action prediction accuracy comparable to \emph{Head + Captured Wrist}, supporting the use of synthesized wrist views as a substitute for captured wrist observations during policy pretraining.
Since \ours requires point-cloud reconstruction and does not currently support real-time wrist-view synthesis, we use captured wrist-view images at policy inference.
Despite using synthesized wrist images during pretraining, the policy successfully handles captured wrist observations at inference, indicating that the difference between synthesized and captured images does not prevent effective transfer.
The improvement in downstream manipulation success over \emph{Head Only} after robot fine-tuning further supports the value of synthesized wrist views for policy pretraining.

\begin{table}[t]
\centering
\caption{Quantitative results of policy learning with different pretraining observations.
\emph{Head + Captured Wrist} is an upper-bound reference using captured wrist videos.
LIBERO results are mean task success rates (\%) over the evaluated 10 tasks.
}
\label{tab:policy_learning}
\small
\setlength{\tabcolsep}{3pt}
\renewcommand{\arraystretch}{1.12}
\begin{tabular*}{\columnwidth}{@{\extracolsep{\fill}}lccc@{}}
\toprule
\shortstack[l]{Pretraining\\observations}
& \shortstack{Position\\error (mm)$\downarrow$}
& \shortstack{Rotation\\MAE (rad)$\downarrow$}
& \shortstack{LIBERO\\SR (\%)$\uparrow$} \\
\midrule
\emph{Head Only}
& 64.4 & 0.288 & 84.2 \\
\emph{Head + Synth. Wrist} (Ours)
& 63.6 & 0.283 & 86.3 \\
\emph{Head + Captured Wrist}
& 63.5 & 0.284 & 88.8 \\
\bottomrule
\end{tabular*}
\end{table}

\section{Conclusion}
In this paper, we present \ours, a framework for synthesizing wrist-view videos from egocentric videos.
\ours combines static and dynamic scene reconstruction with geometry-aware 4D rotary position embeddings and hand-centered visual conditioning to preserve scene structure and hand-object interactions across viewpoints.
Evaluations on Hoi! and EgoPro show improved reconstruction accuracy, with hand-centered conditioning particularly benefiting regions near hand boundaries.
Policies pretrained with generated wrist views achieve action prediction accuracy comparable to that of policies pretrained with captured wrist views.
After robot fine-tuning, they also improve manipulation success on LIBERO-Object over head-only pretraining.
These findings highlight the potential of \ours to expand the use of large-scale human egocentric video datasets for pretraining wrist-conditioned robot policies.

%% file: sec/5_llm_statement.tex
\section*{LLM Usage Statement}
We used an LLM-based assistant, Claude (Anthropic), through its coding agent, in the following parts of this work.
\textbf{Code.} It generated and debugged the code for the experiments, the evaluation, and the figures; the authors reviewed and edited it.
\textbf{Experiments.} It assisted the authors in running and tabulating the experiments they designed and in analyzing the results.
\textbf{Research ideas.} It assisted in refining the authors' ideas and hypotheses; the method, the claims, and the conclusions are the authors'.
\textbf{Related work.} It assisted in searching the literature and in checking the authors' descriptions against the cited papers.
\textbf{Writing.} It drafted, edited, shortened, and proofread the text, tables, and captions under the authors' direction, and gave reviewer-style feedback on the manuscript.
\textbf{Figures.} It generated the plots and the qualitative examples with code and assisted with the diagrams; the authors reviewed and edited them.
\textbf{Data.} No LLM was used to create, synthesize, or annotate data.
The authors directed this work, verified the results and the citations, reviewed all LLM-assisted content, and are responsible for it.

%% file: sec/X_suppl.tex
\clearpage
\maketitlesupplementary

\section{Detailed Experimental Settings}
This section provides additional details on data preparation, scene reconstruction, model implementation, and evaluation for the experiments.
\label{sec:implementation}

\subsection{Datasets and data preparation}
\label{sec:dataset_splits}

\begin{figure}[t]
    \centering
    \includegraphics[width=\linewidth]{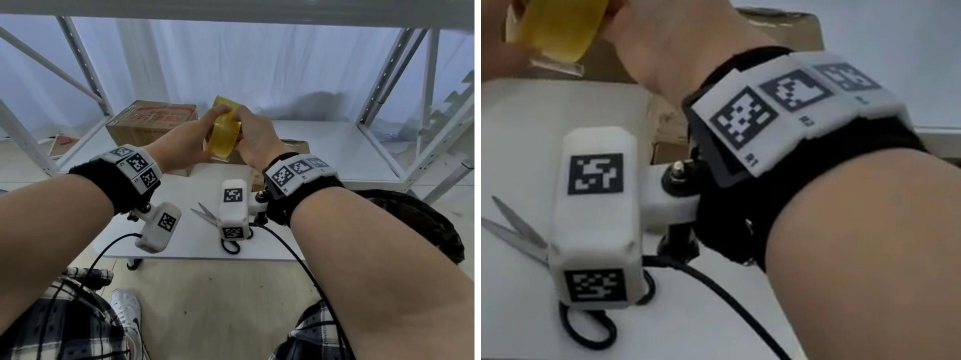}
    \caption{
        \textbf{AprilTags for wrist-camera localization in EgoPro.}
        A head-view frame (left) and an enlarged view of the
        right-wrist camera setup (right).
    }
    \label{fig:apriltag}
\end{figure}

\noindent\textbf{Datasets and splits.}
We split each dataset by take (episode) so that the training, validation, and test sets are disjoint.
Hoi! provides 23 valid takes totaling 56.5 minutes.
EgoPro records both wrists. We use the right wrist as the target view.
We estimate the wrist-camera pose using AprilTags~\cite{olson2011tags} (Fig.~\ref{fig:apriltag}).
Frames showing both wristband and camera tags provide the relative transform between them.
This lets us recover the wrist-camera pose in the head-camera frame even when only the wristband tags are visible.
Of the 23,734 available EgoPro takes, we retain the 4,858 with the highest fraction of frames showing these tags.

We generate two partitions per dataset using different random seeds and the split sizes in Table~\ref{tab:dataset_splits}.
Table~\ref{tab:video_quality} reports the mean over both partitions.
We derive two subsets from the EgoPro test data in Table~\ref{tab:video_quality}.
For Table~\ref{tab:ego2wrist_unseen}, we exclude the training takes of the released Ego2Wrist model, leaving 574 windows from 12 takes, and reuse the same \ours checkpoint.
For Table~\ref{tab:ego2wrist_estimated_poses}, we independently select windows with a right-hand detection in every frame (583 windows from 31 takes).

\begin{table}[t]
    \centering
    \small
    \caption{Numbers of takes in the training, validation, and test sets.}
    \label{tab:dataset_splits}
    \begin{tabular}{lrrr}
        \hline
        Dataset & Training & Validation & Test \\
        \hline
        Hoi!   & 19    & 1  & 3  \\
        EgoPro & 4,810 & 11 & 37 \\
        \hline
    \end{tabular}
\end{table}

\subsection{Implementation details of \ours}
\label{sec:ours_implementation}

\paragraph{Missing geometry.}
To construct the 4D RoPE in Sec.~\ref{sec:video_generation}, we require a 3D position corresponding to the spatial center of each token's patch and the temporal midpoint of its latent interval.
We obtain the ray distance at the patch center using the camera frame closest to this midpoint.
If this distance is invalid, we use the median valid distance within the token's $32\times32$-pixel footprint, followed, if necessary, by the median valid distance over the entire image for that view and frame.
A distance is valid when it is finite and positive.
The selected distance determines a point along the token-center ray.
Clips containing a required frame with no valid distance anywhere in the image are excluded.

\paragraph{Hand-centered conditioning.}
To implement the hand-centered conditioning in Sec.~\ref{sec:hand_conditioning}, we extract final normalized patch features from $384\times384$ crops using frozen DINOv3 ViT-B/16~\cite{DINOv3}.
The projected features are augmented with learned frame-slot and hand embeddings and concatenated into a reference bank of up to 432 valid tokens, with invalid and duplicate slots masked.
Four independent cross-attention adapters, inserted after blocks 12, 24, 36, and 44 (one-based), allow all target spatial tokens to attend to the reference bank for the same latent frame.
Each adapter uses eight heads of 64 dimensions and a bias-free $512\rightarrow4096$ output projection.
Only the reference projector is shared across adapters.

\begin{figure*}[t]
    \centering
    \includegraphics[width=\textwidth]{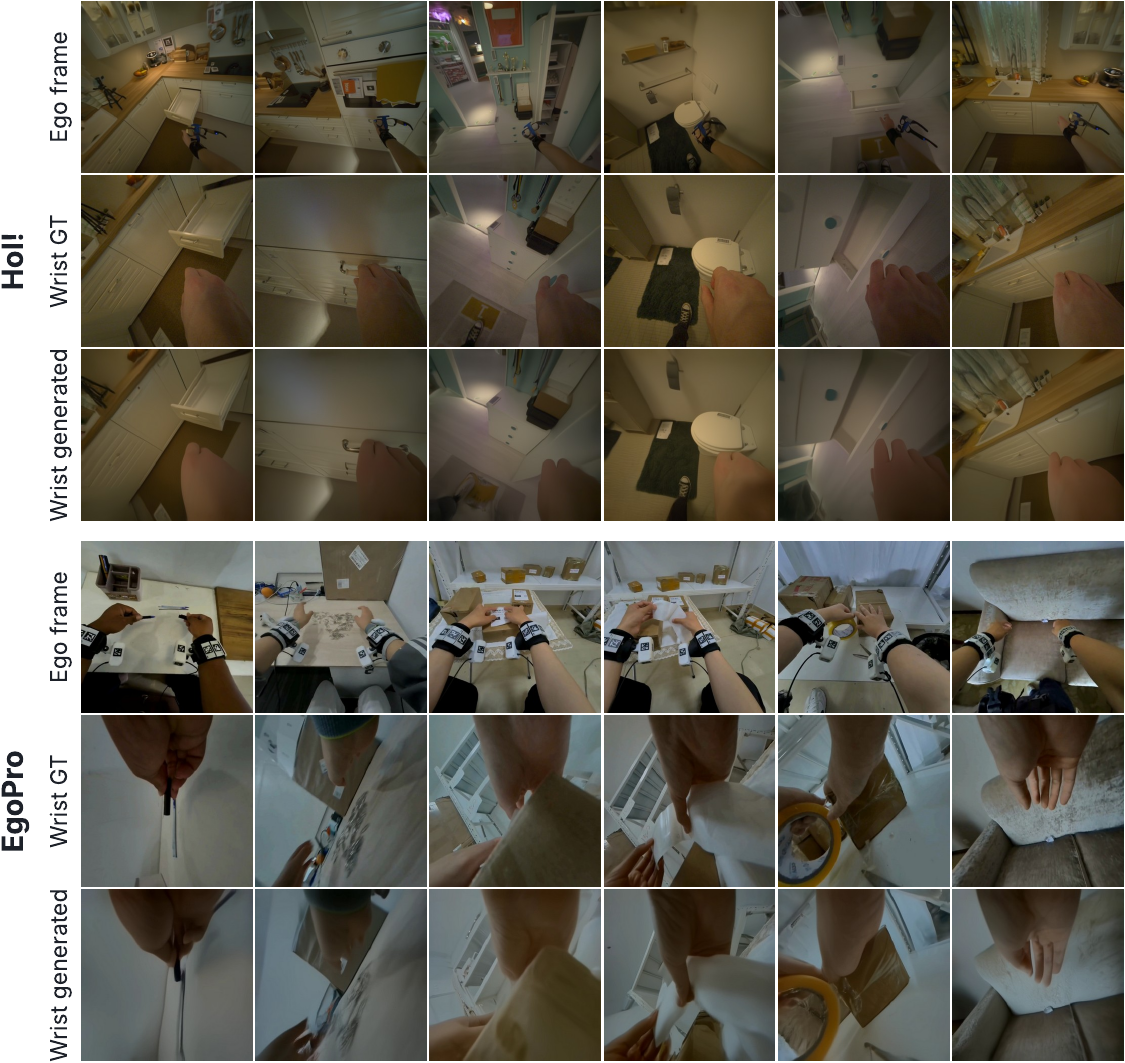}
    \caption{
        \textbf{Additional qualitative results of wrist-view video generation.}
        We show examples from Hoi! (top) and EgoPro (bottom).
        For each dataset, the three rows show the input head-view frames,
        the ground-truth wrist-view frames, and the corresponding
        wrist-view frames generated by \ours, respectively.
    }
    \label{fig:quali_appendix}
\end{figure*}

\paragraph{Training settings.}
We use the same training settings for Hoi! and EgoPro.
Following the official LTX-2 IC-LoRA training implementation~\cite{lightricksicloratrainer}, our custom training pipeline computes the velocity-prediction loss only on target tokens.
Videos contain 81 frames at 30 fps.
We use LoRA with rank 128, $\alpha_{\mathrm{LoRA}}=128$, and zero dropout.
All trainable parameters are optimized using AdamW~\cite{loshchilov2019adamw} with a constant learning rate of $1.0\times10^{-4}$, weight decay of 0.01, and no learning-rate warmup.
The effective batch size is four clips.
Each run is trained for 50,000 optimizer updates, and the final checkpoint is used for evaluation.
Training takes approximately 40 hours per run, excluding validation and checkpoint saving.
Test windows are extracted with a stride of 81 frames and generated independently, without cross-clip state propagation or output stitching.
\paragraph{Wrist-camera pose estimation.}
For the estimated-pose experiment in Table~\ref{tab:ego2wrist_estimated_poses}, we estimate wrist-camera poses from egocentric video using WiLoR~\cite{WiLoR} hand predictions and depth-based forearm reconstruction.
We apply WiLoR-mini~\cite{warmshaowilormini} to undistorted head-view frames using the calibrated focal length and retain the highest-confidence right-hand detection with wrist depth between $0.10$ and $1.20$\,m.
Since the wrist camera is attached to a forearm band, we estimate the forearm axis from nearby depth points using iterative PCA, followed by 15-frame median filtering.
This axis and the palm normal define a forearm coordinate frame.
Twist and depth-bias corrections, together with take-specific mounting transforms, yield initial wrist-camera poses.
A temporal convolutional corrector, supervised by AprilTag poses from 336 training takes, predicts residual rotations and translations in the forearm frame.
At inference, we average predictions from eleven correctors.

We fine-tune \ours for 3,000 steps at a learning rate of $2\times10^{-5}$ using the forearm-model poses before learned correction.
At inference, we use the corrected poses and recompute all pose-dependent inputs, including projected point-cloud videos, world positions, and DINOv3 hand-reference crops.
We select the configuration on validation data and evaluate it once on the test set.

\subsection{Implementation details of baselines}
\label{sec:baseline_implementation}
To facilitate a fair comparison with \ours, we fine-tune the baselines based on their official implementations, retaining the method-specific settings described below.
On both Hoi! and EgoPro, we use common test splits across methods.
We match selected adaptation settings, including the LoRA rank of Wan2.2 and LTX-2, to those of \ours.
At inference, no baseline receives ground-truth wrist-view RGB, and each generates one sample per input without candidate selection.

\textbf{Wan2.2}: We use rank-128 LoRA for Wan2.2~\cite{Wan22} and retain the official sampling step count and expert-specific guidance scales.
\textbf{LTX-2}: We use LTX-2.5 with the official IC-LoRA conditioning, LoRA target modules, and initial learning rate~\cite{LTX2,LTX2ICLoRA}, setting the LoRA rank to 128.
\textbf{EgoX}: We retain the official EgoX~\cite{EgoX} LoRA configuration, including rank 256, and its learning rate and warmup settings.
\textbf{TrajectoryCrafter}: The training stage lengths, learning rates, and batch size match those reported in the original paper~\cite{TrajectoryCrafter}.
We also retain the official DDIM~\cite{song2021ddim} sampler, sampling step count, and guidance scale.
\textbf{Ego2Wrist:}
We use rank-64 LoRA and EMA weights for both the released M0 model~\cite{Ego2WristModel} and our retrained models~\cite{e2w}.
We follow the official prompt construction for EgoPro and use a shared generic prompt for Hoi!, where we replace the missing left-wrist view with a uniform gray video and compute the training loss only on the right wrist.
We center-crop the generated frames to $384\times384$ to remove black borders and resize them to $448\times448$ using bicubic interpolation.

\section{Additional Qualitative Results}
\label{sec:supp_qualitative}

\subsection{Wrist-view video generation}
Figure~\ref{fig:quali_appendix} presents additional qualitative results on Hoi! and EgoPro, complementing the examples in Sec.~\ref{sec:exp_video}.
The examples cover household scenes and tabletop manipulation, with substantial viewpoint differences between the head and wrist cameras.
\ours captures the overall wrist-view perspective and scene appearance, although fine details of hands and manipulated objects can differ from the ground truth.

\begin{figure}[t]
    \centering
    \includegraphics[width=\linewidth]{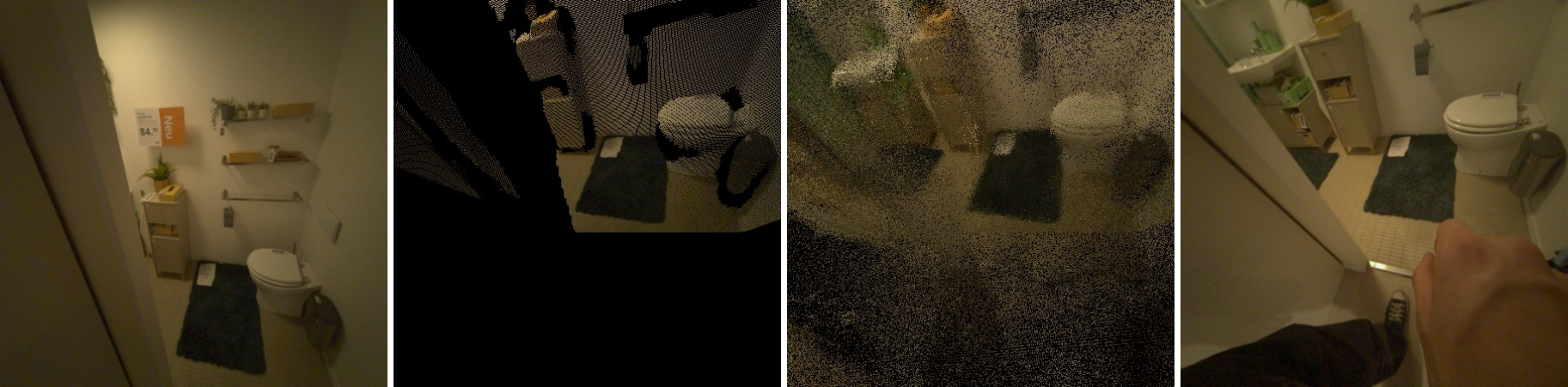}
    \caption{
        \textbf{Point-cloud guidance for wrist-view generation.}
        From left to right: the input head-view frame,
        the per-frame dynamic point cloud projected into the wrist view,
        the combined dynamic and static point clouds projected into the wrist view,
        and the ground-truth wrist-view frame.
        Adding static geometry observed throughout the entire take
        extends the projection coverage beyond the current head view.
    }
    \label{fig:pointclouds}
\end{figure}

Point-cloud conditioning supports the geometric consistency of backgrounds and stationary objects in the generated wrist views (Fig.~\ref{fig:quali_appendix}), including regions not visible in the current head-view frame.
As shown in Fig.~\ref{fig:pointclouds}, adding the static point cloud accumulated throughout the entire take to the per-frame dynamic point cloud improves the coverage of the wrist-view projection (Sec.~\ref{sec:scene_reconstruction}).
Geometry observed in other frames can thus guide generation even when it is not visible in the current head-view frame.

\subsection{Limitations and failure cases}
\label{sec:limitations}
\begin{figure}[t]
    \centering
    \includegraphics[width=\linewidth]{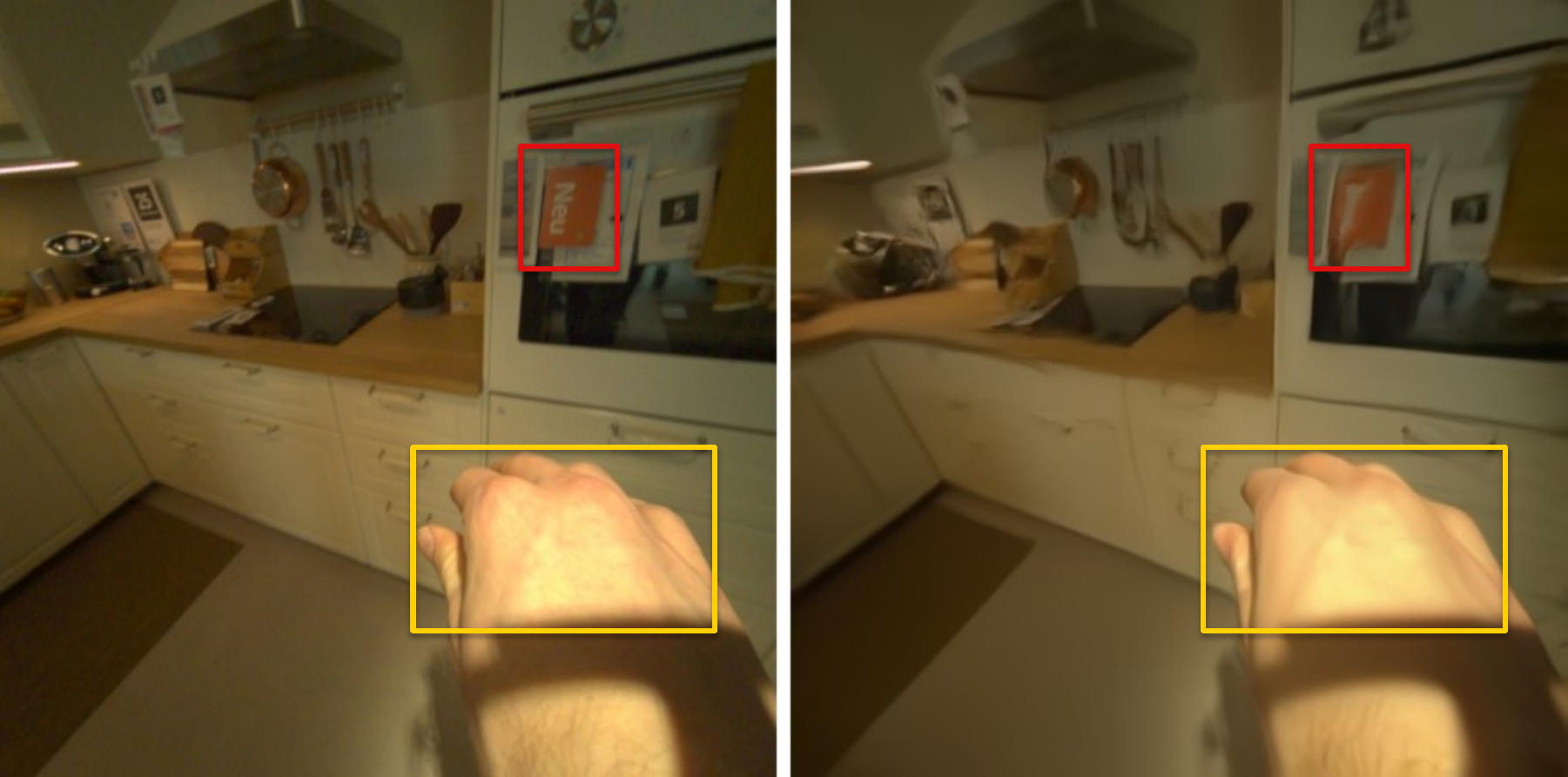}
    \caption{
        \textbf{Fine-detail loss in VAE reconstruction.}
        An original video frame (left) and its reconstruction (right),
    obtained using only the backbone's video VAE encoder and decoder.
    The overall scene layout is retained, but background text
    (red boxes) and hand textures (yellow boxes) become blurred.
    }
    \label{fig:vae_reconstruction}
\end{figure}

Although the generated wrist views capture the overall scene geometry, hand textures and fine details of background objects can appear blurred.
The backbone's LTX-2 video VAE~\cite{LTX2} applies spatial downsampling of $32\times32$ and temporal downsampling by a factor of $8$.
While this compression reduces the computational cost of diffusion training in latent space, direct VAE encoding and decoding already soften hand textures and small object details, as shown in Fig.~\ref{fig:vae_reconstruction}.
This suggests that information loss in the VAE can be one factor behind the loss of fine details in the generated videos.

\begin{figure}[t]
    \centering
    \includegraphics[width=\linewidth]{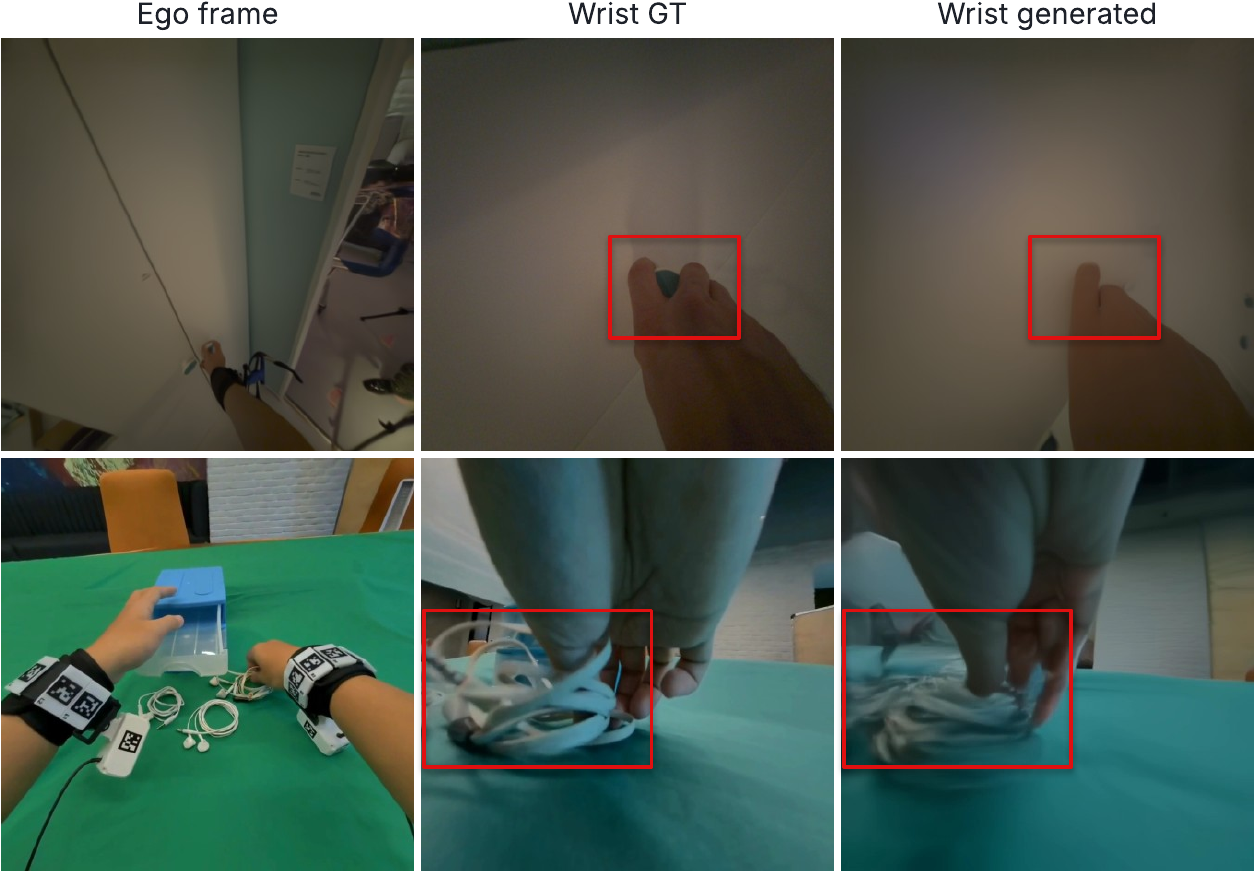}
    \caption{
        \textbf{Failure cases of \ours.}
        Columns show the input head-view frame, the ground-truth wrist view,
        and the generated wrist view.
        The top example shows an incorrect hand shape when the hand
        appears small in the head view.
        The bottom example shows hallucinated cable geometry under partial occlusion.
        Red boxes highlight discrepancies between the generated and
        ground-truth wrist views.
    }
    \label{fig:failure}
\end{figure}

Figure~\ref{fig:failure} shows two additional failure cases.
When the hand is far from the head camera and occupies only a small region of the input, the model may generate an incorrect hand shape (top).
The model can also hallucinate the shape and arrangement of deformable objects, such as cables, when they are partially occluded (bottom).

\begin{figure}[t]
    \centering
    \includegraphics[width=\linewidth]{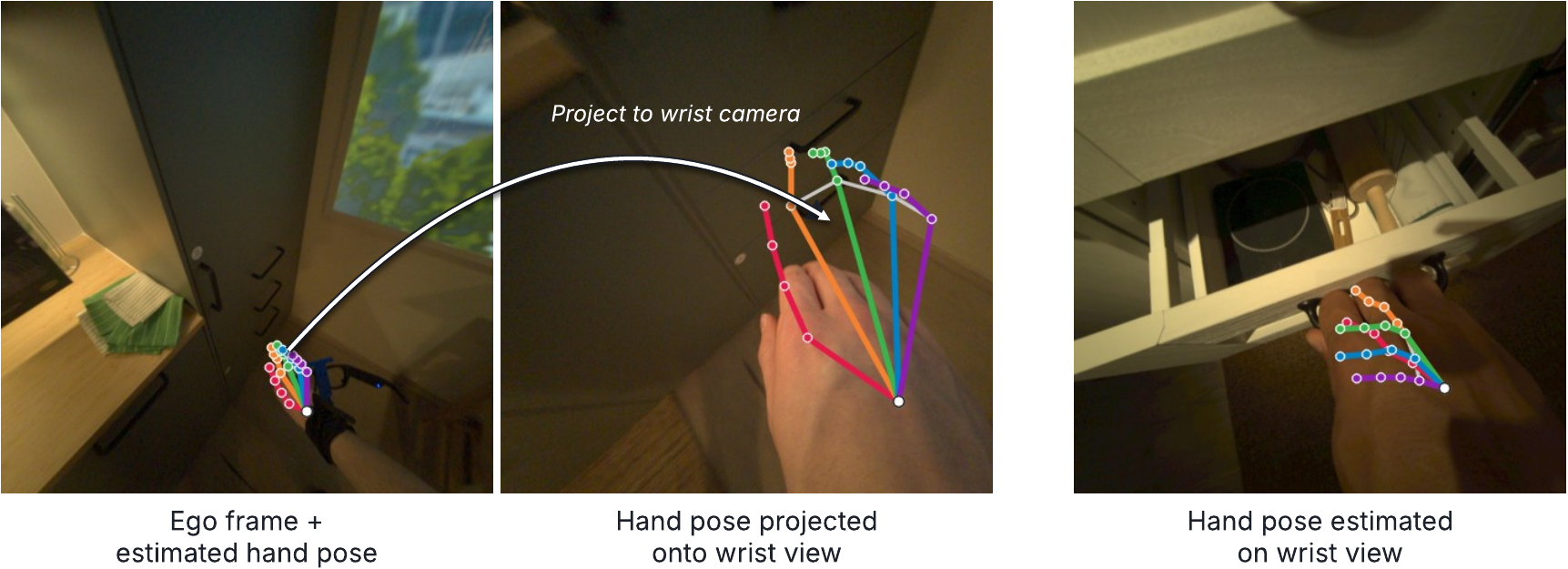}
    \caption{\textbf{Hand-pose estimation across head and wrist views.}
    Left: A hand pose estimated from a head-view image.
    Middle: The same estimated 3D pose projected into the corresponding wrist view.
    Right: A hand pose estimated directly from a wrist-view image.
    }
    \label{fig:hand_pose}
\end{figure}

\begin{table*}[t]
    \centering
    \caption{
        \textbf{Policy evaluation on four LIBERO suites.}
        Per-suite success rates (\%) are reported as mean $\pm$ standard
        deviation over three fine-tuning seeds.
        Each human-pretrained variant uses pretraining seed 0.
        Average is the arithmetic mean of the four reported suite means.
        The highest mean in each column is highlighted in bold.
        All results use our modified LIBERO setup.
    }
    \label{tab:supp_policy}
    \small
    \setlength{\tabcolsep}{4pt}
    \begin{tabular*}{\textwidth}{@{\extracolsep{\fill}}lccccc@{}}
        \toprule
        Pretraining observations
        & Object & Spatial & Goal & Long & Average \\
        \midrule
        No Human Pretraining
        & $82.9 \pm 2.4$
        & $83.9 \pm 2.8$
        & $74.9 \pm 6.9$
        & $35.0 \pm 2.9$
        & $69.2$ \\
        Head Only
        & $84.2 \pm 5.2$
        & $\mathbf{86.5} \pm 2.2$
        & $81.7 \pm 8.3$
        & $42.3 \pm 5.9$
        & $73.7$ \\
        Head + Synth.\ Wrist (Ours)
        & $86.3 \pm 2.7$
        & $\mathbf{86.5} \pm 1.8$
        & $\mathbf{82.8} \pm 5.3$
        & $44.3 \pm 4.9$
        & $75.0$ \\
        Head + Captured Wrist (Upper bound)
        & $\mathbf{88.8} \pm 0.6$
        & $85.3 \pm 0.7$
        & $82.7 \pm 6.0$
        & $\mathbf{46.1} \pm 4.2$
        & $\mathbf{75.7}$ \\
        \bottomrule
    \end{tabular*}
\end{table*}

\section{Motivation for Hand-Centered Visual Conditioning}
\label{sec:hand_conditioning_motivation}

As discussed in Sec.~2.2, we use hand-centered image features instead of explicit skeletons to condition wrist-view video generation.
Here, we present additional observations that motivate this design choice.
While hand-pose conditions are used in prior hand--object interaction video generation methods~\cite{PAM}, obtaining accurate skeletons in the target wrist view is challenging in our setting.

Off-the-shelf hand-pose estimators can produce plausible estimates from head-view images, as illustrated in Fig.~\ref{fig:hand_pose} (left).
However, the close-range perspectives and hand appearances captured by wrist-mounted cameras can be out of distribution for these estimators, leading to frequent failures such as the example in Fig.~\ref{fig:hand_pose} (right).
Although the right hand is visible in every frame of the wrist-view videos, the detector failed to detect it in at least 30\% of the evaluated frames.

Estimating a 3D hand pose from the head view and projecting it into the wrist view does not fully resolve this problem.
As shown in Fig.~\ref{fig:hand_pose} (left and middle), an estimate that appears well aligned in the head view can be substantially misaligned in the wrist view.
Even small depth errors can cause large misalignments in the wrist view.
We therefore adopt the hand-centered visual conditioning described in Sec.~3.4.

\section{Additional Policy Learning Experiments}
\label{sec:supp_policy}

\subsection{Experimental settings}

To further support the policy-learning results in Table~\ref{tab:policy_learning}, we evaluate on three additional LIBERO suites---Spatial, Goal, and Long---alongside Object, and include a baseline without human pretraining.
We follow the architecture and LIBERO setup described in Sec.~\ref{sec:exp_policy}.
All human-pretrained variants use the same training frames.
The \emph{No Human Pretraining} baseline retains the pretrained vision-language backbone but randomly initializes the action expert and state/action projections.
Fine-tuning uses a batch size of 64 and three random seeds.
The policy executes only the first action of each predicted 50-step chunk and replans at every environment step.

\subsection{Results}

Table~\ref{tab:supp_policy} compares pretraining observations across suites with different task requirements.
Overall, pretraining on human videos improves policy performance,
with wrist views providing further gains on average over head views alone.
Synthesized and captured wrist views yield comparable average performance, supporting the use of generated wrist videos as an effective way to augment human video datasets for policy pretraining.

%% file: main.bib
@inproceedings{ReCamMaster,
  author = {Jianhong Bai and Menghan Xia and Xiao Fu and Xintao Wang and Lianrui Mu and Jinwen Cao and Zuozhu Liu and Haoji Hu and Xiang Bai and Pengfei Wan and Di Zhang},
  title = {{ReCamMaster}: Camera-Controlled Generative Rendering from A Single Video},
  booktitle = {ICCV},
  year = {2025},
  eprint = {2503.11647},
  archivePrefix = {arXiv},
  url = {https://arxiv.org/abs/2503.11647}
}

@inproceedings{TrajectoryCrafter,
  author = {Wangbo Yu and Wenbo Hu and Jinbo Xing and Ying Shan},
  title = {{TrajectoryCrafter}: Redirecting Camera Trajectory for Monocular Videos via Diffusion Models},
  booktitle = {ICCV},
  year = {2025},
  eprint = {2503.05638},
  archivePrefix = {arXiv},
  url = {https://arxiv.org/abs/2503.05638}
}

@inproceedings{EgoX,
  author = {Taewoong Kang and Kinam Kim and Dohyeon Kim and Minho Park and Junha Hyung and Jaegul Choo},
  title = {{EgoX}: Egocentric Video Generation from a Single Exocentric Video},
  booktitle = {CVPR},
  year = {2026},
  eprint = {2512.08269},
  archivePrefix = {arXiv},
  url = {https://arxiv.org/abs/2512.08269}
}

@inproceedings{BulletTime,
  author = {Yiming Wang and Qihang Zhang and Shengqu Cai and Tong Wu and Jan Ackermann and Zhengfei Kuang and Yang Zheng and Frano Raji{\v{c}} and Siyu Tang and Gordon Wetzstein},
  title = {{BulletTime}: Decoupled Control of Time and Camera Pose for Video Generation},
  booktitle = {CVPR},
  year = {2026},
  eprint = {2512.05076},
  archivePrefix = {arXiv},
  url = {https://arxiv.org/abs/2512.05076}
}

@article{WristWorld,
  author = {Zezhong Qian and Xiaowei Chi and Yuming Li and Shizun Wang and Zhiyuan Qin and Xiaozhu Ju and Sirui Han and Shanghang Zhang},
  title = {{WristWorld}: Generating Wrist-Views via {4D} World Models for Robotic Manipulation},
  journal = {arXiv preprint arXiv:2510.07313},
  year = {2025},
  eprint = {2510.07313},
  archivePrefix = {arXiv},
  url = {https://arxiv.org/abs/2510.07313}
}

@article{HANDI,
  author = {Yayuan Li and Zhi Cao and Jason J. Corso},
  title = {{HANDI}: Hand-Centric Text-and-Image Conditioned Video Generation},
  journal = {arXiv preprint arXiv:2412.04189},
  year = {2025},
  note = {Version 5},
  eprint = {2412.04189},
  archivePrefix = {arXiv},
  url = {https://arxiv.org/abs/2412.04189}
}

@inproceedings{PAM,
  author = {Gao, Mingju and Yang, Kaisen and Gao, Huan-ang and Li, Bohan and Ding, Ao and Li, Wenyi and Yu, Yangcheng and Liu, Jinkun and Xu, Shaocong and Niu, Yike and Chi, Haohan and Chen, Hao and Tang, Hao and Zhang, Yu and Yi, Li and Zhao, Hao},
  title = {{PAM}: A Pose-Appearance-Motion Engine for Sim-to-Real {HOI} Video Generation},
  booktitle = {Proceedings of the IEEE/CVF Conference on Computer Vision and Pattern Recognition (CVPR)},
  pages = {15954--15965},
  year = {2026},
  eprint = {2603.22193},
  archivePrefix = {arXiv},
  url = {https://arxiv.org/abs/2603.22193}
}

@article{EgoVLA,
  author = {Ruihan Yang and Qinxi Yu and Yecheng Wu and Rui Yan and Borui Li and An-Chieh Cheng and Xueyan Zou and Yunhao Fang and Xuxin Cheng and Ri-Zhao Qiu and Hongxu Yin and Sifei Liu and Song Han and Yao Lu and Xiaolong Wang},
  title = {{EgoVLA}: Learning Vision-Language-Action Models from Egocentric Human Videos},
  journal = {arXiv preprint arXiv:2507.12440},
  year = {2025},
  eprint = {2507.12440},
  archivePrefix = {arXiv},
  url = {https://arxiv.org/abs/2507.12440}
}

@inproceedings{EgoScale,
  author = {Ruijie Zheng and Dantong Niu and Yuqi Xie and Jing Wang and Mengda Xu and Yunfan Jiang and Fernando Casta{\~n}eda and Fengyuan Hu and You Liang Tan and Letian Fu and Trevor Darrell and Furong Huang and Yuke Zhu and Danfei Xu and Linxi Fan},
  title = {{EgoScale}: Scaling Dexterous Manipulation with Diverse Egocentric Human Data},
  booktitle = {Conference on Robot Learning},
  year = {2026},
  eprint = {2602.16710},
  archivePrefix = {arXiv},
  url = {https://arxiv.org/abs/2602.16710}
}

@inproceedings{LAPA,
  author = {Ye, Seonghyeon and Jang, Joel and Jeon, Byeongguk and Joo, Se June and Yang, Jianwei and Peng, Baolin and Mandlekar, Ajay and Tan, Reuben and Chao, Yu-Wei and Lin, Bill Yuchen and Liden, Lars and Lee, Kimin and Gao, Jianfeng and Zettlemoyer, Luke and Fox, Dieter and Seo, Minjoon},
  title = {Latent Action Pretraining from Videos},
  booktitle = {International Conference on Learning Representations (ICLR)},
  year = {2025},
  eprint = {2410.11758},
  archivePrefix = {arXiv},
  url = {https://arxiv.org/abs/2410.11758}
}

@article{RwoR,
  author = {Liang Heng and Xiaoqi Li and Shangqing Mao and Jiaming Liu and Ruolin Liu and Jingli Wei and Yu-Kai Wang and Yueru Jia and Chenyang Gu and Rui Zhao and Shanghang Zhang and Hao Dong},
  title = {{RwoR}: Generating Robot Demonstrations from Human Hand Collection for Policy Learning without Robot},
  journal = {arXiv preprint arXiv:2507.03930},
  year = {2025},
  eprint = {2507.03930},
  archivePrefix = {arXiv},
  url = {https://arxiv.org/abs/2507.03930}
}

@article{Human2Dex,
  author = {Jiachen Zhang and Yuanyuan Li and Shaqi Luo},
  title = {{Human2Dex}: Dexterous Robot Learning from Wrist-Centric Human Demonstrations},
  journal = {arXiv preprint arXiv:2610.13119},
  year = {2026},
  eprint = {2610.13119},
  archivePrefix = {arXiv},
  url = {https://arxiv.org/abs/2610.13119}
}

@article{WARPED,
  author = {Harry Freeman and Chung Hee Kim and George Kantor},
  title = {{WARPED}: Wrist-Aligned Rendering for Robot Policy Learning from Egocentric Human Demonstrations},
  journal = {arXiv preprint arXiv:2604.10809},
  year = {2026},
  eprint = {2604.10809},
  archivePrefix = {arXiv},
  url = {https://arxiv.org/abs/2604.10809}
}

@misc{EgoSuite,
  author = {Zhou, Neil},
  title = {{EgoSuite-Open100K}: 100,000 Hours of Egocentric Human Data for Physical {AI}},
  howpublished = {Lightwheel AI, \url{https://huggingface.co/blog/LightwheelAI/egosuite-open100k}},
  year = {2026},
  note = {Published August 26, 2026. Accessed November 12, 2026},
  url = {https://huggingface.co/blog/LightwheelAI/egosuite-open100k}
}

@inproceedings{HANCE,
  author = {Tomoya Kaichi and Motonari Kambara and Yanan Wang and Koki Seno and Ryosuke Korekata and Mori Kurokawa and Chihiro Ono and Komei Sugiura},
  title = {Hand-Centric Interaction Representation for Vision-Language-Action Models},
  booktitle = {IROS},
  year = {2026},
  pages = {15412--15419},
  url = {https://rasevents.org/uploads/documents/pdfviewer/bb/80/237329-4642.pdf}
}

@inproceedings{DROID,
  author = {Alexander Khazatsky and Karl Pertsch and Suraj Nair and Ashwin Balakrishna and Sudeep Dasari and Siddharth Karamcheti and Soroush Nasiriany and Mohan Kumar Srirama and Lawrence Yunliang Chen and Kirsty Ellis and Peter David Fagan and Joey Hejna and Masha Itkina and Marion Lepert and others},
  title = {{DROID}: A Large-Scale In-the-Wild Robot Manipulation Dataset},
  booktitle = {RSS},
  year = {2024},
  eprint = {2403.12945},
  archivePrefix = {arXiv},
  url = {https://arxiv.org/abs/2403.12945}
}

@inproceedings{PlanSeqLearn,
  author = {Murtaza Dalal and Tarun Chiruvolu and Devendra Chaplot and Ruslan Salakhutdinov},
  title = {{Plan-Seq-Learn}: Language Model Guided {RL} for Solving Long Horizon Robotics Tasks},
  booktitle = {International Conference on Learning Representations},
  year = {2024},
  eprint = {2405.01534},
  archivePrefix = {arXiv},
  url = {https://arxiv.org/abs/2405.01534}
}

@inproceedings{DiffusionPolicy,
  author = {Cheng Chi and Siyuan Feng and Yilun Du and Zhenjia Xu and Eric Cousineau and Benjamin Burchfiel and Shuran Song},
  title = {Diffusion Policy: Visuomotor Policy Learning via Action Diffusion},
  booktitle = {Proceedings of Robotics: Science and Systems},
  year = {2023},
  eprint = {2303.04137},
  archivePrefix = {arXiv},
  url = {https://diffusion-policy.cs.columbia.edu/}
}

@article{pi05,
  author = {{Physical Intelligence} and Kevin Black and Noah Brown and James Darpinian and Karan Dhabalia and Danny Driess and Adnan Esmail and Michael Equi and Chelsea Finn and others},
  title = {{$\pi_{0.5}$}: A Vision-Language-Action Model with Open-World Generalization},
  journal = {arXiv preprint arXiv:2504.16054},
  year = {2025},
  eprint = {2504.16054},
  archivePrefix = {arXiv},
  url = {https://arxiv.org/abs/2504.16054}
}

@inproceedings{LoRA,
  author = {Edward J. Hu and Yelong Shen and Phillip Wallis and Zeyuan Allen-Zhu and Yuanzhi Li and Shean Wang and Lu Wang and Weizhu Chen},
  title = {{LoRA}: Low-Rank Adaptation of Large Language Models},
  booktitle = {ICLR},
  year = {2022},
  url = {https://openreview.net/forum?id=nZeVKeeFYf9}
}

@INPROCEEDINGS{MegaSaM,
  author={Li, Zhengqi and Tucker, Richard and Cole, Forrester and Wang, Qianqian and Jin, Linyi and Ye, Vickie and Kanazawa, Angjoo and Holynski, Aleksander and Snavely, Noah},
  booktitle={2025 IEEE/CVF Conference on Computer Vision and Pattern Recognition (CVPR)}, 
  title={{MegaSaM}: Accurate, Fast, and Robust Structure and Motion from Casual Dynamic Videos}, 
  year={2025},
  volume={},
  number={},
  pages={10486-10496},}

@inproceedings{EgoHOS,
  title={Fine-Grained Egocentric Hand-Object Segmentation: Dataset, Model, and Applications},
  author={Zhang, Lingzhi and Zhou, Shenghao and Stent, Simon and Shi, Jianbo},
  booktitle={European Conference on Computer Vision (ECCV)},
  pages={127--145},
  year={2022},
}

@InProceedings{RAFT,
author="Teed, Zachary
and Deng, Jia",
title="{RAFT}: Recurrent All-Pairs Field Transforms for Optical Flow",
booktitle="European Conference on Computer Vision (ECCV)",
year="2020",
pages="402--419",
}

@inproceedings{Hoi,
  author = {Engelbracht, Tim and Zurbr{\"u}gg, Ren{\'e} and Wohlrapp, Matteo
            and B{\"u}chner, Martin and Valada, Abhinav and Pollefeys, Marc
            and Blum, Hermann and Bauer, Zuria},
  title = {{Hoi!} - A Multimodal Dataset for Force-Grounded, Cross-View Articulated Manipulation},
  booktitle = {Proceedings of the IEEE/CVF Conference on Computer Vision and Pattern Recognition (CVPR)},
  month = jun,
  year = {2026},
  pages = {8880--8890},
  url = {https://hoi-dataset.ethz.ch/}
}

@article{SmolVLA,
  author = {Shukor, Mustafa and Aubakirova, Dana and Capuano, Francesco
            and Kooijmans, Pepijn and Palma, Steven and Zouitine, Adil
            and Aractingi, Michel and Pascal, Caroline and Russi, Martino
            and Marafioti, Andres and Alibert, Simon and Cord, Matthieu
            and Wolf, Thomas and Cadene, Remi},
  title = {{SmolVLA}: A Vision-Language-Action Model for Affordable and Efficient Robotics},
  journal = {arXiv preprint arXiv:2506.01844},
  year = {2025},
  url = {https://arxiv.org/abs/2506.01844}
}

@inproceedings{LIBERO,
  author = {Liu, Bo and Zhu, Yifeng and Gao, Chongkai and Feng, Yihao
            and Liu, Qiang and Zhu, Yuke and Stone, Peter},
  title = {{LIBERO}: Benchmarking Knowledge Transfer for Lifelong Robot Learning},
  booktitle = {Advances in Neural Information Processing Systems},
  volume = {36},
  year = {2023},
  url = {https://proceedings.neurips.cc/paper_files/paper/2023/hash/8c3c666820ea055a77726d66fc7d447f-Abstract-Datasets_and_Benchmarks.html}
}

@inproceedings{Phantom,
  title = {Phantom: Training Robots Without Robots Using Only Human Videos},
  author = {Lepert, Marion and Fang, Jiaying and Bohg, Jeannette},
  booktitle = {Conference on Robot Learning},
  year = {2025}
}

@article{ORBSLAM3,
  author = {Campos, Carlos and Elvira, Richard and G{\'o}mez Rodr{\'i}guez, Juan J. and Montiel, Jos{\'e} M. M. and Tard{\'o}s, Juan D.},
  title = {{ORB-SLAM3}: An Accurate Open-Source Library for Visual, Visual--Inertial, and Multimap {SLAM}},
  journal = {IEEE Transactions on Robotics},
  volume = {37},
  number = {6},
  pages = {1874--1890},
  year = {2021},
  doi = {10.1109/TRO.2021.3075644},
  url     = {https://github.com/UZ-SLAMLab/ORB_SLAM3}
}

@inproceedings{COLMAP,
  author    = {Sch{\"o}nberger, Johannes Lutz and Frahm, Jan-Michael},
  title     = {Structure-from-Motion Revisited},
  booktitle = {Proceedings of the IEEE Conference on Computer Vision and Pattern Recognition (CVPR)},
  year      = {2016},
  url       = {https://colmap.github.io/}
}

@inproceedings{VGGTOmega,
  author    = {Wang, Jianyuan and Chen, Minghao and Zhang, Shangzhan and Karaev, Nikita and Sch{\"o}nberger, Johannes and Labatut, Patrick and Bojanowski, Piotr and Novotny, David and Vedaldi, Andrea and Rupprecht, Christian},
  title     = {{VGGT-$\Omega$}},
  booktitle = {Proceedings of the IEEE/CVF Conference on Computer Vision and Pattern Recognition (CVPR)},
  year      = {2026},
  url       = {https://arxiv.org/abs/2605.15195}
}

@article{LTX2,
  author  = {HaCohen, Yoav and Brazowski, Benny and Chiprut, Nisan and Bitterman, Yaki and Kvochko, Andrew and Berkowitz, Avishai and Shalem, Daniel and Lifschitz, Daphna and Moshe, Dudu and Porat, Eitan and Richardson, Eitan and Shiran, Guy and Chachy, Itay and Chetboun, Jonathan and Finkelson, Michael and Kupchick, Michael and Zabari, Nir and Guetta, Nitzan and Kotler, Noa and Bibi, Ofir and Gordon, Ori and Panet, Poriya and Benita, Roi and Armon, Shahar and Kulikov, Victor and Inger, Yaron and Shiftan, Yonatan and Melumian, Zeev and Farbman, Zeev},
  title   = {{LTX-2}: Efficient Joint Audio-Visual Foundation Model},
  journal = {arXiv preprint arXiv:2601.03233},
  year    = {2026},
  url     = {https://arxiv.org/abs/2601.03233}
}

@misc{LTX25,
  author = {{Lightricks}},
  title = {{LTX-2.5}: Video, Audio \& World Simulation},
  howpublished = {Hugging Face model card, \url{https://huggingface.co/Lightricks/LTX-2.5}},
  year = {2026},
  note = {Accessed November 17, 2026},
  url          = {https://huggingface.co/Lightricks/LTX-2.5}
}

@misc{LTX2ICLoRA,
  author = {{Lightricks}},
  title = {{IC-LoRA}},
  howpublished = {LTX Documentation, \url{https://docs.ltx.io/open-source-model/usage-guides/ic-lo-ra/}},
  year = {n.d},
  note = {Accessed November 17, 2026},
  url          = {https://docs.ltx.io/open-source-model/usage-guides/ic-lo-ra}
}

@article{DINOv3,
  author  = {Sim{\'e}oni, Oriane and Vo, Huy V. and Seitzer, Maximilian and Baldassarre, Federico and Oquab, Maxime and Jose, Cijo and Khalidov, Vasil and Szafraniec, Marc and Yi, Seungeun and Ramamonjisoa, Micha{\"e}l and Massa, Francisco and Haziza, Daniel and Wehrstedt, Luca and Wang, Jianyuan and Darcet, Timoth{\'e}e and Moutakanni, Th{\'e}o and Sentana, Leonel and Roberts, Claire and Vedaldi, Andrea and Tolan, Jamie and Brandt, John and Couprie, Camille and Mairal, Julien and J{\'e}gou, Herv{\'e} and Labatut, Patrick and Bojanowski, Piotr},
  title   = {{DINOv3}},
  journal = {arXiv preprint arXiv:2508.10104},
  year    = {2025},
  url     = {https://arxiv.org/abs/2508.10104}
}

@inproceedings{FlowMatching,
  author    = {Lipman, Yaron and Chen, Ricky T. Q. and Ben-Hamu, Heli and Nickel, Maximilian and Le, Matt},
  title     = {Flow Matching for Generative Modeling},
  booktitle = {International Conference on Learning Representations (ICLR)},
  year      = {2023},
  url       = {https://openreview.net/forum?id=PqvMRDCJT9t}
}

@article{Wan22,
  author  = {{Team Wan} and Wang, Ang and Ai, Baole and Wen, Bin and Mao, Chaojie and Xie, Chen-Wei and Chen, Di and Yu, Feiwu and Zhao, Haiming and Yang, Jianxiao and Zeng, Jianyuan and Wang, Jiayu and Zhang, Jingfeng and Zhou, Jingren and Wang, Jinkai and Chen, Jixuan and Zhu, Kai and Zhao, Kang and Yan, Keyu and Huang, Lianghua and Feng, Mengyang and Zhang, Ningyi and Li, Pandeng and Wu, Pingyu and Chu, Ruihang and Feng, Ruili and Zhang, Shiwei and Sun, Siyang and Fang, Tao and Wang, Tianxing and Gui, Tianyi and Weng, Tingyu and Shen, Tong and Lin, Wei and Wang, Wei and Wang, Wei and Zhou, Wenmeng and Wang, Wente and Shen, Wenting and Yu, Wenyuan and Shi, Xianzhong and Huang, Xiaoming and Xu, Xin and Kou, Yan and Lv, Yangyu and Li, Yifei and Liu, Yijing and Wang, Yiming and Zhang, Yingya and Huang, Yitong and Li, Yong and Wu, You and Liu, Yu and Pan, Yulin and Zheng, Yun and Hong, Yuntao and Shi, Yupeng and Feng, Yutong and Jiang, Zeyinzi and Han, Zhen and Wu, Zhi-Fan and Liu, Ziyu},
  title   = {Wan: Open and Advanced Large-Scale Video Generative Models},
  journal = {arXiv preprint arXiv:2503.20314},
  year    = {2025},
  url     = {https://arxiv.org/abs/2503.20314}
}

@article{SSIM,
  author  = {Wang, Zhou and Bovik, Alan C. and Sheikh, Hamid R. and Simoncelli, Eero P.},
  title   = {Image Quality Assessment: From Error Visibility to Structural Similarity},
  journal = {IEEE Transactions on Image Processing},
  volume  = {13},
  number  = {4},
  pages   = {600--612},
  year    = {2004},
  doi     = {10.1109/TIP.2003.819861},
  url     = {https://www.cns.nyu.edu/~lcv/ssim/}
}

@inproceedings{LPIPS,
  author    = {Zhang, Richard and Isola, Phillip and Efros, Alexei A. and Shechtman, Eli and Wang, Oliver},
  title     = {The Unreasonable Effectiveness of Deep Features as a Perceptual Metric},
  booktitle = {Proceedings of the IEEE Conference on Computer Vision and Pattern Recognition (CVPR)},
  pages     = {586--595},
  year      = {2018},
  url       = {https://openaccess.thecvf.com/content_cvpr_2018/html/Zhang_The_Unreasonable_Effectiveness_CVPR_2018_paper.html}
}

@inproceedings{SAM3,
  author    = {Carion, Nicolas and Gustafson, Laura and Hu, Yuan-Ting and Debnath, Shoubhik and Hu, Ronghang and Suris Coll-Vinent, Didac and Ryali, Chaitanya and Alwala, Kalyan Vasudev and Khedr, Haitham and Huang, Andrew and Lei, Jie and Ma, Tengyu and Guo, Baishan and Kalla, Arpit and Marks, Markus and Greer, Joseph and Wang, Meng and Sun, Peize and R{\"a}dle, Roman and Afouras, Triantafyllos and Mavroudi, Effrosyni and Xu, Katherine and Wu, Tsung-Han and Zhou, Yu and Momeni, Liliane and Hazra, Rishi and Ding, Shuangrui and Vaze, Sagar and Porcher, Francois and Li, Feng and Li, Siyuan and Kamath, Aishwarya and Cheng, Ho Kei and Doll{\'a}r, Piotr and Ravi, Nikhila and Saenko, Kate and Zhang, Pengchuan and Feichtenhofer, Christoph},
  title     = {{SAM 3}: Segment Anything with Concepts},
  booktitle = {International Conference on Learning Representations (ICLR)},
  year      = {2026},
  url       = {https://proceedings.iclr.cc/paper_files/paper/2026/hash/e0982cbc81401df3430ee1ff780dc7a2-Abstract-Conference.html}
}

@article{TecoGAN,
  author    = {Chu, Mengyu and Xie, You and Mayer, Jonas and
               Leal-Taix{\'e}, Laura and Thuerey, Nils},
  title     = {Learning Temporal Coherence via Self-Supervision
               for {GAN}-based Video Generation},
  journal   = {ACM Transactions on Graphics},
  volume    = {39},
  number    = {4},
  articleno = {75},
  year      = {2020},
  doi       = {10.1145/3386569.3392457}
}

@inproceedings{WiLoR,
  author    = {Potamias, Rolandos Alexandros and Zhang, Jinglei and
               Deng, Jiankang and Zafeiriou, Stefanos},
  title     = {{WiLoR}: End-to-end {3D} Hand Localization and Reconstruction in-the-wild},
  booktitle = {Proceedings of the IEEE/CVF Conference on Computer Vision and Pattern Recognition (CVPR)},
  year      = {2025},
  pages     = {12242--12254},
  doi       = {10.1109/CVPR52734.2025.01143}
}

@article{e2w,
  title   = {{Ego2Wrist}: Bootstrapping Wrist-View Synthesis from Egocentric Video},
  author  = {Zeng, Ziyao and Sun, Xiatao and Wang, Hao and Guo, Ziyu and Yao, Youheng and Ni, Jingcheng and Gao, Shenyuan and Yang, Fengyu and Zhang, Renrui and Liu, Bangya and Rakita, Daniel},
  journal = {arXiv preprint arXiv:2611.29850},
  year    = {2026}
}

@misc{Ego2WristModel,
  author = {{adonis126}},
  title = {{Ego2Wrist} ({M0})},
  howpublished = {Hugging Face model repository, \url{https://huggingface.co/adonis126/Ego2Wrist}},
  year = {2026},
  note = {Accessed December 12, 2026},
  url          = {https://huggingface.co/adonis126/Ego2Wrist}
}

@article{PSNR,
  author  = {Huynh-Thu, Q. and Ghanbari, M.},
  title   = {Scope of validity of {PSNR} in image/video quality assessment},
  journal = {Electronics Letters},
  year    = {2008},
  volume  = {44},
  number  = {13},
  pages   = {800--801},
  doi     = {10.1049/el:20080522}
}

@inproceedings{AlexNet,
  author    = {Krizhevsky, Alex and Sutskever, Ilya and Hinton, Geoffrey E.},
  title     = {{ImageNet} Classification with Deep Convolutional Neural Networks},
  booktitle = {Advances in Neural Information Processing Systems},
  volume    = {25},
  year      = {2012}
}

@article{su2024roformer,
  author = {Su, Jianlin and Ahmed, Murtadha and Lu, Yu and Pan, Shengfeng and Bo, Wen and Liu, Yunfeng},
  title = {{RoFormer}: Enhanced Transformer with Rotary Position Embedding},
  journal = {Neurocomputing},
  volume = {568},
  pages = {127063},
  year = {2024},
  doi = {10.1016/j.neucom.2023.127063}
}

@inproceedings{olson2011tags,
  author = {Olson, Edwin},
  title = {{AprilTag}: A Robust and Flexible Visual Fiducial System},
  booktitle = {IEEE International Conference on Robotics and Automation (ICRA)},
  pages = {3400--3407},
  year = {2011},
  doi = {10.1109/ICRA.2011.5979561}
}

@inproceedings{loshchilov2019adamw,
  author = {Loshchilov, Ilya and Hutter, Frank},
  title = {Decoupled Weight Decay Regularization},
  booktitle = {International Conference on Learning Representations (ICLR)},
  year = {2019}
}

@inproceedings{song2021ddim,
  author = {Song, Jiaming and Meng, Chenlin and Ermon, Stefano},
  title = {Denoising Diffusion Implicit Models},
  booktitle = {International Conference on Learning Representations (ICLR)},
  year = {2021}
}

@misc{warmshaowilormini,
  author = {{warmshao}},
  title = {{WiLoR-mini}},
  howpublished = {GitHub repository, \url{https://github.com/warmshao/WiLoR-mini}},
  year = {n.d},
  note = {Accessed December 21, 2026}
}

@misc{lightricksicloratrainer,
  author = {{Lightricks}},
  title = {{LTX-2} Trainer: Video-to-Video Training Strategy for {IC-LoRA}},
  howpublished = {\href{https://github.com/Lightricks/LTX-2/blob/main/packages/ltx-trainer/src/ltx_trainer/training_strategies/video_to_video.py}{GitHub source code}},
  year = {n.d},
  note = {Accessed December 21, 2026}
}
